%% file: main.tex
\ifdefined\pdfoutput
  \pdfoutput=1
\fi

\documentclass[ijoc,nonblindrev]{informs3}

\OneAndAHalfSpacedXII

\usepackage{amsmath}
\usepackage{amssymb}
\usepackage{booktabs}
\usepackage{float}
\usepackage{listings}
\usepackage{tikz}
\usetikzlibrary{arrows.meta,backgrounds,calc,fit}
\usepackage{pgfplots}
\pgfplotsset{compat=1.18}
\usepgfplotslibrary{groupplots}
\usepackage{placeins}
\usepackage{adjustbox}

\lstdefinestyle{leanstyle}{
  basicstyle=\small\ttfamily,
  keywordstyle=\bfseries,
  commentstyle=\itshape,
  morekeywords={def,theorem,structure,abbrev,where,fun,by,intro,exact,refine,
                have,let,match,with,Type,Prop,axiom,if,then,else,some,none},
  morecomment=[l]{--},
  columns=fullflexible,
  keepspaces=true,
  showstringspaces=false,
  xleftmargin=1.5em
}
\lstnewenvironment{lean}{\lstset{style=leanstyle}}{}

\newcommand{\code}[1]{\texttt{#1}}

\newcounter{algo}[section]
\renewcommand{\thealgo}{\thesection.\arabic{algo}}
\newcounter{algoline}

\usepackage{natbib}
 \bibpunct[, ]{(}{)}{,}{a}{}{,}%
 \def\bibfont{\small}%

\TheoremsNumberedThrough
\EquationsNumberedThrough

\usepackage[authormarkup=none,markup=underlined,commentmarkup=footnote]{changes}
\usepackage{color}
\setcommentmarkup{\footnote{{\bf #2 \arabic{authorcommentcount}:} \IfIsColored{\color{authorcolor}}{}{#1}}}
\definechangesauthor[color=violet]{AE}

\begin{document}

\renewcommand{\theARTICLETOP}{}
\RRHFirstLine{}
\RRHSecondLine{}
\LRHFirstLine{}
\LRHSecondLine{}

\TITLE{Cut Generation with Large Language Models and Formal Verification}

\ARTICLEAUTHORS{%
\AUTHOR{Yuan Sun\textsuperscript{a}, Andreas T. Ernst\textsuperscript{b},
Xiaodong Li\textsuperscript{c}, Angus Kenny\textsuperscript{b},
Simon Bowly\textsuperscript{d}}
\AFF{\textsuperscript{a}La Trobe Business School, La Trobe University, Bundoora, VIC, 3086, AU\\[1pt]
\textsuperscript{b}School of Mathematics, Monash University, Clayton, VIC, 3800, AU\\[1pt]
\textsuperscript{c}School of Computing Technologies, RMIT University, Melbourne, VIC, 3000, AU\\[1pt]
\textsuperscript{d}Gurobi Optimization, Melbourne, VIC, AU}
} 

\ABSTRACT{%
Cutting planes are an important component of modern mixed integer programming solvers. However, developing a new cut family traditionally requires substantial effort from optimisation experts to prove its validity and design an effective separation algorithm. In this paper, we develop a Neuro-Symbolic Cut Generation (NSCG) framework to automate this process. We use a large language model (LLM) to propose cut families and their separation algorithms, while Lean~4 checks their mathematical properties required. For each generated family, the LLM needs to prove that every cut is valid for the integer-feasible solutions of all problem instances. For each separator, it needs to prove that every returned cut belongs to the family and is violated by a fractional solution supplied at run time. An invalid cut cannot pass formal verification and thus cannot reach the solver. We apply NSCG to the capacitated vehicle routing problem (CVRP) and the maximum edge-disjoint paths problem. The experimental results show that NSCG can generate certified cut families with little manual effort, and that adding these cuts helps Gurobi solve both problems more efficiently than the default solver. Furthermore, after refinement with solver feedback, NSCG generates a cut family that is competitive with well-established separators for the CVRP.
}



\maketitle
\begingroup\makeatletter\long\def\@makefntext#1{\noindent\raggedright #1}\makeatother
{\renewcommand{\thefootnote}{}%
\footnotetext{Email addresses: \EMAIL{yuan.sun@latrobe.edu.au} (Yuan Sun),
\EMAIL{andreas.ernst@monash.edu} (Andreas T. Ernst), \EMAIL{xiaodong.li@rmit.edu.au}
(Xiaodong Li), \EMAIL{gus.kenny@monash.edu} (Angus Kenny), \EMAIL{bowly@gurobi.com}
(Simon Bowly)}}\endgroup

\section{Introduction}\label{sec:intro}

Cutting planes are one of the most important components of modern mixed integer programming (MIP) solvers \citep{bixby2007progress}. A valid and useful cut removes part of the linear programming (LP) relaxation but no integer-feasible solution, thus potentially tightening the dual bound and improving the branch-and-bound search \citep{cornuejols2008valid}. However, developing a new cut family typically requires substantial effort from optimisation experts, who need to identify inequalities that exploit the problem structure, prove that they are valid, and design an efficient separator to find violated members. As a result, problem-specific cut families have been developed mainly for well-studied problems, such as the vehicle routing problems \citep{lysgaard2004new}.

Recent advances in large language models (LLMs) provide an opportunity to reduce this reliance on expert effort. LLMs have been used to design heuristics~\citep{romera2024funsearch,liu2024eoh,ye2024reevo} and generate families of inequalities for MIP~\citep{yazdani2025sage}. However, these generated outputs are evaluated on a set of test instances, and such testing does not establish a general correctness guarantee. In a separate line of work, LLMs have been used to generate formal proofs of challenging mathematical problems~\citep{ren2025deepseekprover}, including problems from the International
Mathematical Olympiad~\citep{hubert2026alphaproof},
as well as proofs that a MIP reformulation is correct with respect to a reference formulation~\citep{robbins2026flare}.
In these approaches, a proof assistant independently checks each generated proof, so an accepted output is guaranteed to be correct.

In this paper, we bring these two lines of work together and develop a Neuro-Symbolic Cut Generation (NSCG) framework, in which an LLM proposes cut families, separators, and their proofs, while Lean~4 checks the proofs. The framework has two main generation stages. First, we freeze a human-reviewed Lean encoding of the MIP formulation and ask the LLM to generate a cut family with a proof that its cuts are valid for all integer-feasible solutions of this formulation. Second, we freeze the accepted cut family and ask the LLM to generate its separator. The separator may search for candidates heuristically, but the LLM must prove that, whenever the separator is called with an LP relaxation solution at run time, every cut it returns belongs to the accepted family and cuts off that solution.

Each accepted separator is compiled by Lean to C, so that it can be called directly from a MIP solver callback. However, the compiled separator may be slow, as it is written mainly to make its correctness proof manageable. When callback speed is particularly important,
the search can instead be written in the language of the solver interface, and
a compiled Lean function then certifies every cut it returns. We apply NSCG to
the capacitated vehicle routing problem (CVRP) and the maximum edge-disjoint
paths problem (MEDP), and evaluate the generated cut families in Gurobi. For
the CVRP, we also refine the generated families using solver feedback and compare the resulting separator with those of CVRPSEP, a widely used separation package for the CVRP \citep{lysgaard2004new}. The main contributions of this paper are summarised as follows.

\begin{enumerate}
\item We develop NSCG, a framework in which an LLM generates cut families and Lean checks their proofs of validity, so that the accepted families are provably valid.

\item We extend formal certification to the separators that generate these cuts at run time, so that every cut added to the MIP solver is certified by Lean to be valid.

\item We show empirically that the generated cuts help Gurobi solve the CVRP and the MEDP more efficiently. With refinement using solver feedback, NSCG generates a cut family whose separator is competitive with the well-established separators of CVRPSEP.
\end{enumerate}

The remainder of this paper is organised as follows. In
Section~\ref{sec:related}, we review the related literature. In
Section~\ref{sec:framework}, we describe the proposed NSCG framework.
Sections~\ref{sec:cvrp} and~\ref{sec:medp} present the case studies on the CVRP and the MEDP, respectively. For each problem, we describe the formulation, the generated cut families, and the computational results. The last section concludes the paper and discusses potential directions for future research.

\section{Related Work}\label{sec:related}

We review the related work in three categories: 1) learning within branch-and-cut; 2) generating algorithms and optimisation models; and 3) formal certification and LLM-based theorem proving. We discuss only representative studies most closely related to our work.

Machine learning (ML) has been used to make decisions inside branch-and-cut. \citet{khalil2016learning} learned a branching rule by imitating strong branching, while \citet{gasse2019learn2branch} used a graph convolutional neural network to learn a branching policy. For cutting planes, \citet{paulus2022learning} trained a model to select cuts by looking ahead at their effect, and \citet{lawless2025llmcuts} used LLMs to configure which of a solver's existing separators should be enabled. These methods decide which branch, cut, or separator is likely to be useful, but they choose from components whose mathematical validity has already been established. In contrast, NSCG asks an LLM to generate a cut family that is not specified in advance and to prove its validity before it is used.

LLMs have been increasingly used to generate optimisation techniques that were traditionally designed by human experts. \citet{romera2024funsearch} developed FunSearch, which uses an LLM to propose programs and an evaluator to select better ones, and applied it to discover heuristics for online bin packing. \citet{novikov2025alphaevolve} followed a similar approach in AlphaEvolve and improved a scheduling heuristic for data centres. \citet{liu2024eoh} generated heuristics for routing and packing problems, and \citet{ye2024reevo} used an LLM as a hyper-heuristic with a reflection mechanism. LLMs have also been used to formulate optimisation models from natural-language descriptions \citep{ramamonjison2023nl4opt,ahmaditeshnizi2024optimus,xiao2024chainofexperts,amarasinghe2026business}. Closest to our work, \citet{yazdani2025sage} developed SAGE, in which LLMs evolve reusable families of ``acceleration inequalities'' for MIP. In these methods, a generated program, model, or inequality is generally accepted if it executes, agrees with a reference solution, or improves solution quality or computational time on a set of test instances. However, this does not provide proof that the generated component is correct for all instances. This is important for cut generation, as an invalid cut can remove an optimal solution without any warning. In contrast, our NSCG accepts a cut family only when its validity is proved for all problem instances, and it also certifies each cut returned by the separator.

Our work is also related to formal certification in combinatorial optimisation. A certifying algorithm returns a result with a certificate that can be checked independently by a simpler verifier \citep{mcconnell2011certifying,alkassar2011certifying}. For example, \citet{cheung2017vipr} developed VIPR, a certificate format that allows the optimal value returned by an exact MIP solver to be checked independently, and \citet{eifler2023gomory} extended this to Gomory mixed-integer cuts. \citet{bogaerts2022certified} developed certificates for symmetry and dominance breaking. These methods typically start from a fixed, human-designed algorithm and make its output checkable. More recently, LLMs have been used to generate formal proofs that are checked by a proof assistant such as Lean~4 \citep{moura2021lean4}. For example, \citet{hubert2026alphaproof} developed AlphaProof to prove olympiad-level mathematical problems, and \citet{robbins2026flare} developed FLARE to prove that a MIP reformulation is correct with respect to a reference formulation. In these approaches, the theorem to be proved is given in advance. In contrast, NSCG asks an LLM to generate both what needs to be proved and the corresponding proofs, i.e., the cut families and separators together with their proofs. Thus the challenge is not only to generate proofs, but also to ensure that the generated cut family is relevant and that the separator implements the same family. Section~\ref{sec:framework} explains how NSCG structures and controls the generation process to address this challenge.

\section{A Neuro-Symbolic Framework for Cut Generation}\label{sec:framework}

Fig.~\ref{fig:overview} summarises the four steps of the NSCG framework. First,
we encode the MIP formulation in Lean, manually review it, and then freeze it.
Second, an LLM generates a cut family together with a proof of its validity.
Third, after the family is accepted and frozen, the LLM generates a separator
and proves that every cut it returns belongs to the family and is violated by the LP solution it receives at run time. Finally, we compile the accepted separator to C
and connect it to a MIP solver. This order is important, since the cut family and the separator are each
checked against a specification fixed in an earlier step, and a later step
cannot change an earlier one to make its proof easier.

\input{fig-overview}

\subsection{Specifying the MIP formulation}\label{sec:formulation}

We first specify the MIP formulation against which the validity of generated cuts will be checked. We start from the mathematical formulation of a given problem and encode its instance data, decision variables and their bounds, constraints, and integrality requirements in Lean. These define the integer-feasible solutions of an instance. We do not need the objective function in the proofs, as the validity of a cut does not depend on it. We use rational numbers so that the formal proofs do not depend on floating-point arithmetic.

The Lean model may be written by hand or with the help of an LLM. In either case, we manually review it against the mathematical formulation. To make the review easier, the Lean model follows the same structure as the mathematical formulation, with a separate part for each group of constraints. We also check that the model passed to the MIP solver matches the same formulation. This ensures that a cut proved valid for the Lean model is also valid for the solver model, to which the cut is added.

After this review, we freeze the Lean model and record a cryptographic digest, i.e., a short fingerprint of the reviewed files. Each time Lean checks a cut family or separator, we recompute this fingerprint and compare it with the recorded value. Any change to the Lean model produces a different fingerprint, so the cut family or separator is rejected. Thus the LLM can use the Lean model but cannot modify it to make a validity proof easier, for example, by changing the definition of an integer-feasible solution.
\subsection{Cut-family generation and acceptance}\label{sec:whatmust}

After the Lean model is frozen, we use an LLM to generate cut families for it. We define a common interface for the generated cut families to follow. For an arbitrary problem instance, let $X$ denote its integer-feasible solution set. A cut can be written as
\[
  \sum_j a_jx_j \ge \beta,
\]
where $x_j$ is a decision variable of the MIP formulation, $a_j$ is its
coefficient, and $\beta$ is the right-hand side. A cut family contains three parts: 1) an index set $\mathcal M$; 2) a mapping that assigns one cut to each index $\mu\in \mathcal M$; and 3) a proof that all of these cuts are valid. An index identifies one cut in the family and may contain, for example, a subset, a sequence, or a vector of weights. For each index $\mu$, the mapping specifies the coefficients $a_j^\mu$ and the right-hand side $\beta^\mu$, and the proof must establish that
\[
  \sum_j a_j^\mu x_j \ge \beta^\mu
  \qquad \text{for every } \mu\in \mathcal M \text{ and } x\in X.
\]
Since the instance is arbitrary, one proof covers all instances of the problem. Thus the interface fixes the form of a cut family and the validity statement that needs to be proved, while the LLM generates the index set, the mapping, and the proof.

Any condition under which a cut is valid should be part of the definition of the index set $\mathcal M$. For example, if a cut is valid only when a subset has a given property, then only subsets with this property can belong to $\mathcal M$. Since the validity statement covers every index in $\mathcal M$, the LLM cannot define a broader family and prove only an easier special case. The index set also restricts the separator in the next step, as the separator must return indices in $\mathcal M$ rather than arbitrary cuts.

In each generation run, the LLM receives the frozen Lean model and the interface, and returns the three parts of a cut family. As both inputs are frozen, the LLM cannot change the validity statement or add assumptions to it. Lean then checks the cut family against the interface and accepts it only if it has the required form and its proof establishes the validity statement. A dependency audit also checks the axioms used by the proof and rejects the cut family if the proof uses an added axiom, a placeholder for a missing proof, or another unproved claim. Hence we do not need to check the validity of an accepted cut family manually.

Note that validity does not imply that a cut family is useful. For example, a restatement of an existing MIP constraint is a valid cut, but it cannot cut off any feasible solution of the LP relaxation. To discourage such cuts, the generation prompt includes the existing MIP constraints and accepted families and asks the LLM not to restate or simply combine them. We then use empirical tests to evaluate the usefulness of the accepted families.

\subsection{Separator generation and verification}\label{sec:sepgeneration}

After Lean accepts a cut family, we freeze it and use the LLM to generate a separator for it. We again define a common interface for the generated separators to follow. The separator takes as input an LP solution $\bar{x}$ supplied by the MIP solver at run time, and returns a list of indices in $\mathcal M$. Since each index identifies one cut in the accepted family, every returned cut is valid for all integer-feasible solutions. In addition, the separator needs to come with a Lean proof that every returned cut is violated by $\bar{x}$, i.e., 
\begin{equation} 
\sum_j a_j^\mu\bar{x}_j < \beta^\mu \qquad \text{for every returned index } \mu. \label{eq:violation} 
\end{equation} 
Thus the interface fixes which cuts the separator can return and the test for violation, while the LLM generates only the search procedure and its violation proof.

Note that $\bar{x}$ is not known when the separator is generated, since it is supplied by the MIP solver at run time and changes every time the separator is called. The proof therefore cannot be about a particular $\bar{x}$. Instead, it shows that for every possible $\bar{x}$, every cut returned by the separator is violated by $\bar{x}$. Such a proof is possible because the separator can check the violation itself before returning a cut. For example, suppose the separator computes $\sum_j a_j^\mu\bar{x}_j$ for each candidate index $\mu$, and adds $\mu$ to the returned list only if this value is less than $\beta^\mu$. Then every returned cut is violated by $\bar{x}$ by construction, and the proof does not depend on the values of $\bar{x}$. Hence, Lean checks the proof once at compile time, and no proof is needed when the separator is called.

As with cut families, Lean checks the separator and its proof against the frozen family and the interface, and the dependency audit rejects any added axiom or missing proof. Thus every cut returned by an accepted separator belongs to the family and is violated by $\bar{x}$. However, the interface does not restrict how the separator searches for candidates, and the search may be exact or heuristic. For example, it may try promising candidates first or stop after a given limit. The separator may therefore miss a violated cut. In particular, a separator that always returns an empty list satisfies the interface, although it is not useful. We evaluate the usefulness of an accepted separator empirically, after connecting it to a MIP solver as described in Section~\ref{sec:execution}.

\subsection{Executing the separators in a MIP solver}\label{sec:execution}\label{sec:fast}

After Lean accepts a separator, we compile it to C with the Lean compiler and connect it to a MIP solver through an adapter. The adapter passes each LP solution from the solver to the separator and adds the returned cuts to the solver. Since the MIP solver represents an LP solution in floating point, while the Lean separator uses exact rational values, the adapter rounds the LP solution to a common denominator. It then re-evaluates every returned cut at the original LP solution, and adds the cut to the solver only if it is still violated. This rounding may cause the separator to miss a cut, but it cannot cause an invalid cut to be added, as the validity of a cut does not depend on the LP solution.

However, the compiled separator can be slow, as it is written mainly to make its proof manageable. It often uses finite sets, exact rational arithmetic, and repeated calculations, which simplify the proof but slow down the separation. To address this, we instruct the LLM to rewrite the separator for speed. The rewritten separator should return the same cuts as the original one, and only its implementation should change, for example, by replacing finite sets with arrays, using integers over a common denominator instead of rational numbers, and reusing quantities computed in earlier iterations. The faster separator then goes through the same checks as the original one, and thus has the same formal guarantee.

The faster Lean separator may still carry some overhead. In particular, the LP solution must be converted to the data representation used by Lean, and Lean checks array accesses at run time. These costs are small for one call, but may become significant when the separator is called many times during the MIP search. To reduce this overhead, we can instead instruct the LLM to write the search in the language of the solver, such as C++, and use Lean only to certify its output. The search returns a list of candidate indices. For each candidate, a compiled Lean function, generated by the LLM for the accepted family, decides whether it belongs to the index set $\mathcal M$, and if so, returns the corresponding cut. The solver code then adds a returned cut only if it is violated by the LP solution. Therefore the search does not need a proof, and every cut added to the solver is certified by Lean to be valid. This option is suitable when membership in $\mathcal M$ is easy to check.

\section{Case Study: Capacitated Vehicle Routing Problem}\label{sec:cvrp}

In this section, we apply NSCG to the CVRP. We first introduce the MIP formulation and its Lean model in Section~\ref{sec:cvrp-formulation}. We then generate five cut families, each with a separator, and evaluate their efficacy in Section~\ref{sec:cvrp-first}. Next, we use solver feedback on a set of training instances to guide the generation of another cut family, and compare its separator with well-established separators in Section~\ref{sec:cvrp-r006}. Finally, we examine whether the resulting family and its separator generalise to new instances in Section~\ref{sec:cvrp-test}.

\subsection{Formulation}\label{sec:cvrp-formulation}

The objective of the CVRP is to find $K$ vehicle routes that start and end at a depot, serve each customer exactly once, respect the vehicle capacity, and minimise the total travel cost \citep{toth2014vrp,laporte2009fifty}. Let $N=\{1,\ldots,n\}$ denote the set of customers, let node $0$ denote the depot, and let $V=\{0\}\cup N$ and $A=\{(i,j)\in V\times V:i\ne j\}$ denote the sets of nodes and arcs, respectively. Customer $i$ has positive demand $d_i$, each vehicle has capacity $Q>0$, and the cost of traversing arc $(i,j)$ is $c_{ij}$. We use the directed single-commodity-flow formulation \citep{gouveia1995projection}, in which $y_{ij}$ indicates whether arc $(i,j)$ is used, and $f_{ij}$ denotes the load carried on that arc. Setting $d_0=0$, we have
\begin{align}
\min\quad & \sum_{(i,j)\in A} c_{ij}y_{ij} \label{eq:cvrp-obj}\\
\text{s.t.}\quad
& \sum_{j:(i,j)\in A} y_{ij}=1,
  \quad \sum_{j:(j,i)\in A} y_{ji}=1 && i\in N, \label{eq:cvrp-degree}\\
& \sum_{j\in N}y_{0j}=K,
  \quad \sum_{j\in N}y_{j0}=K, \label{eq:cvrp-depot}\\
& \sum_{j:(j,i)\in A}f_{ji}-\sum_{j:(i,j)\in A}f_{ij}=d_i
  && i\in N, \label{eq:cvrp-flow}\\
& \sum_{j\in N}f_{0j}=\sum_{i\in N}d_i,
  \quad \sum_{j\in N}f_{j0}=0, \label{eq:cvrp-depotflow}\\
& d_jy_{ij}\le f_{ij}\le (Q-d_i)y_{ij} && (i,j)\in A, \label{eq:cvrp-link}\\
& y_{ij}\in\{0,1\},\quad f_{ij}\ge 0 && (i,j)\in A. \label{eq:cvrp-domain}
\end{align}

The degree constraints \eqref{eq:cvrp-degree} and \eqref{eq:cvrp-depot} require each customer to be visited exactly once and $K$ vehicles to leave and return to the depot. Constraints \eqref{eq:cvrp-flow}--\eqref{eq:cvrp-link} ensure that each customer receives its demand and that the load on each used arc does not exceed the vehicle capacity. As every customer has positive demand, they also eliminate subtours that do not visit the depot. Our Lean model follows Eqs.~\eqref{eq:cvrp-degree}--\eqref{eq:cvrp-domain}. It uses rational numbers to represent $y$ and $f$, and requires only $y$ to be integral. As described in Section~\ref{sec:formulation}, we manually review the Lean model and the solver model against this formulation before generating any cuts.

\subsection{Efficacy of the generated cut families}\label{sec:cvrp-first}\label{sec:cvrp-seven-way}

We use Claude Opus 5 with high reasoning effort in Claude Code to generate five cut families for the above Lean model, with a separator for each family. Table~\ref{tab:cvrp-summary} gives their short names, and Appendix~\ref{app:cvrp} provides a brief description of the families and their separators. Lean checks the complete proofs, which we will make publicly available on GitHub, together with the source code, once the paper is accepted. We can observe that most of the generated families are related to known inequalities. For example, R001 generalises the rounded capacity cuts \citep{lysgaard2004new}, and R004 lifts a capacity cut in a way similar to the multistar inequalities \citep{letchford2002multistar}.

We evaluate the generated families on the CVRP instances in sets A and P of CVRPLIB \citep{uchoa2017new} with fewer than \(50\) customers. Note that the node count in an instance name includes the depot. For example, A-n32-k5 has \(31\) customers and five vehicles. However, the default Gurobi solver solves five of these instances, namely P-n16-k8, P-n19-k2, P-n20-k2, P-n21-k2, and P-n22-k2, to optimality in less than one second, leaving almost no room for a cut separator to improve the result. We therefore exclude these five instances and use the remaining \(22\) instances in our experiments. We conduct all experiments on a ten-core machine using Gurobi 13.0.2 with one thread, random seed \(1\), \code{PreCrush=1}, and otherwise default settings, including its own cutting planes. We add the generated cuts as user cuts in the \code{MIPNODE} callback.

To compare performance across instances, we use a score that accounts for both the solving time and the final dual bound. If a run proves optimality after \(t\) seconds, its score is \(2-t/T\), where \(T\) is the cutoff time. Otherwise, its score is \((B-L)/(O-L)\), clipped to \([0,1]\), where \(B\) is its final dual bound, \(O\) is the optimal objective value, and \(L\) is the objective value of the initial LP relaxation. This score basically measures the proportion of the initial gap closed by the final dual bound. Thus a solved run always has a higher score than an unsolved run, and higher scores indicate better performance in both cases.

We compare seven methods: the default Gurobi solver, the default solver with each of the five separators (+R001 to +R005), and the default solver with all five (+All). For each family, we use the faster Lean separator described in Section~\ref{sec:execution}. We set a cutoff time of \(100\) seconds for each run and restrict separation to the first \(200\) branch-and-bound nodes. We use the same settings for all five separators, without tuning them individually. Table~\ref{tab:cvrp-summary} summarises the results, and Table~\ref{tab:a-seven-way} in Appendix~\ref{app:extra-cvrp} gives the results on each instance.

\begin{table}[tp]
\caption{Results on the \(22\) instances for the default solver and the five generated separators, used individually and together, with a cutoff time of \(100\) seconds. Gap denotes the mean gap between the final dual bound and the optimum. W/T/L gives the number of instances on which a method scores higher than, the same as, or lower than the default solver. Cuts is the mean number of cuts added through the callback per run, and Callback is the mean time per run spent calling the separators in the callback.}
\label{tab:cvrp-summary}
\centering
\small
\begin{tabular}{@{}llrrrcrr@{}}
\toprule
Method & Cut family & Score & Solved & Gap & W/T/L & Cuts & Callback (s) \\
\midrule
Default & -- & 0.840 & 3 & 3.18\% & -- & -- & -- \\
+R001 & Tail-capacity knapsack & \textbf{1.128} & \textbf{8} & \textbf{1.77\%} & \textbf{21}/1/0 & 343 & 1.2 \\
+R002 & Load-infeasible path & 0.859 & 5 & 3.12\% & 7/5/10 & 120 & 1.5 \\
+R003 & Prefix-load path & 0.835 & 4 & 3.18\% & 6/4/12 & 240 & 4.7 \\
+R004 & Depot-return-lifted capacity & 0.876 & 5 & 2.99\% & 11/4/7 & 32 & 1.2 \\
+R005 & Load-conflict star & 0.858 & 4 & 3.16\% & 8/3/11 & 35 & 0.7 \\
+All & All five & 1.106 & \textbf{8} & 1.79\% & \textbf{21}/0/1 & 714 & 7.6 \\
\bottomrule
\end{tabular}
\end{table}

We can observe that the default solver proves optimality on only three of the \(22\) instances, while R001 and the pooled method (+All) solve eight instances each. Adding R001 increases the mean score from \(0.840\) to \(1.128\) and reduces the mean gap from \(3.18\%\) to \(1.77\%\). R001 performs at least as well as the default solver on every instance, and improves the final dual bound on \(18\) of the \(19\) instances that the default solver leaves open, with a tie on the remaining one. This is unsurprising, as rounded capacity cuts are a key ingredient of branch-and-cut algorithms for the CVRP \citep{naddef2002branch,lysgaard2004new}, and R001 includes them as a special case.

However, using all five separators together does not improve on R001 overall. R001 alone produces the best result on \(15\) of the \(22\) instances and has a higher mean score, while the pooled method does so on only eight (see Appendix~\ref{app:extra-cvrp}). This can be explained by the individual results of R002 to R005. Their scores range from \(0.835\) to \(0.876\), close to that of the default solver, and R002, R003, and R005 lose against it more often than they win. The numbers of cuts added suggest two reasons for these results. First, the separators of R004 and R005 rarely find a violated cut, adding only \(32\) and \(35\) cuts per run, respectively. Second, R002 and R003 add many more cuts (\(120\) and \(240\) per run) without a clear improvement, which indicates that their cuts are weak rather than rare.

The certified separators are sufficiently fast to use in the callback. On average, the Lean separators take \(1.2\) seconds per run for R001 and \(7.6\) seconds for the pooled method, out of \(100\) seconds. However, the separation time and the scores depend on the \(200\)-node limit. If we allow separation at every node, R001 and the pooled method still score higher than the default solver (\(1.080\) and \(0.929\)), but R002 to R005 score lower (\(0.685\) to \(0.822\)), as their separation then takes between \(18\) and \(59\) seconds per run. Both with and without the node limit, R001 has the highest mean score among the seven methods.

\subsection{Guiding cut generation with solver feedback}\label{sec:cvrp-r006}

We now investigate whether solver feedback on a set of training instances can guide the generation of a more effective separator. We use the \(22\) instances from Section~\ref{sec:cvrp-first} as training instances. In each iteration, the LLM receives as feedback the results of the previously generated separators on each instance, namely the score, the solving time, the final gap, the number of nodes explored, the number of cuts added, and the time spent in separation. It can then generate a new family, extend an accepted family, or modify the search of an accepted separator. In each case, the result must pass the same Lean checks as in Section~\ref{sec:framework}. 

We carried out this process in a single Claude Code session using Claude Fable 5.2. In total, the session used about \(2.1\) million output tokens, including those spent on running the experiments and on unsuccessful candidate families. The result is a family that we call exit-charged satellite capacity cuts (R006), described below. Unlike R001 to R005, the separator of R006 uses a C++ search for efficiency, and a compiled Lean function certifies each candidate, as described in Section~\ref{sec:execution}. Hence, although the search has no proof, every cut added to the solver is certified by Lean to be valid. Note that the parameters of this separator were also tuned on the training instances.

R006 extends the rounded capacity cuts \citep{lysgaard2004new} with satellite terms. Each member is defined by a customer set \(S\subseteq N\), a set \(T\subseteq N\setminus S\) of satellite customers, an exit charge \(e\ge0\), and a mode, either full or single. The exit charge is a threshold on the demand of the customers next to a satellite. The inequality takes the form
\begin{equation}
 a\,y(\delta^-(S))\;-\;b\sum_{t\in T}M_t(y)\ \ge\ r ,
 \label{eq:r007-cut}
\end{equation}
where \(y(\delta^-(S))\) counts the arcs entering \(S\), i.e., the number of times the routes enter \(S\). In the full mode, the satellite term \(M_t(y)\) is the number of arcs between satellite \(t\) and \(S\), minus the number of arcs between \(t\) and nodes outside \(S\) with demand below \(e\), including the depot when \(e>0\). In the single mode, only the arcs between \(t\) and one chosen customer of \(S\) count positively, and those between \(t\) and the other customers of \(S\) count negatively. The idea is that a route entering \(S\) may also serve a satellite and, next to it, a customer with demand at least \(e\). The capacity used for these customers is then not available to \(S\), so more routes may be needed than the rounded capacity cut requires. If the other neighbour of the satellite is instead the depot or a customer with demand below \(e\), then \(M_t(y)\) is at most zero, and the satellite is not charged. When \(T=\emptyset\), a member of R006 reduces to a rounded capacity cut, and when \(e=0\), a member in the full mode takes the form of a homogeneous multistar inequality \citep{letchford2002multistar}. The coefficients \(a,b\ge0\) and \(r\) must satisfy a small integer knapsack condition, which ensures that every member is valid. We give the full definition, the main idea of the proof, and its separator in Appendix~\ref{app:r006}.

We compare R006 with the separators of the CVRPSEP package \citep{lysgaard2004new}, which is commonly used in branch-and-cut algorithms for the CVRP. The package provides separators for rounded capacity (CAP), multistar (MSTAR), strengthened comb (COMB), hypotour (HTOUR), and framed capacity inequalities. We run CAP, MSTAR, COMB, and HTOUR individually, and all four together, denoted CVRPSEP. As these separators and R006 are fast, we allow separation at every node instead of only the first \(200\) nodes, while keeping all other settings as in Section~\ref{sec:cvrp-first}, including the cutoff time of \(100\) seconds. We exclude the framed capacity separator because, without the node limit, it failed to terminate on three training instances and stopped with a memory fault on three others. 

\begin{table}[tp]
\caption{Results of R006, the CVRPSEP separators, and the default solver on the \(22\) training instances, with a cutoff time of \(100\) seconds. Gap denotes the mean gap between the final dual bound and the optimum. W/T/L gives the number of instances on which a method scores higher than, the same as, or lower than the default solver. Cuts is the mean number of cuts added through the callback per run, and Callback is the mean time per run spent in the callback.}
\label{tab:cvrp-seven-full}
\centering
\small
\begin{tabular}{@{}llrrrcrr@{}}
\toprule
Method & Cut families & Score & Solved & Gap & W/T/L & Cuts & Callback (s) \\
\midrule
Default & -- & 0.840 & 3 & 3.18\% & -- & -- & -- \\
CAP & Rounded capacity & 1.434 & 13 & 0.82\% & 22/0/0 & 68716 & 16.1 \\
MSTAR & Multistar & 1.478 & 14 & 0.74\% & 22/0/0 & 25592 & 2.5 \\
COMB & Strengthened comb & 1.076 & 7 & 1.95\% & 20/0/2 & 31029 & 6.0 \\
HTOUR & Hypotour & 0.855 & 4 & 2.98\% & 12/2/8 & 61238 & 5.2 \\
CVRPSEP & All four above & 1.446 & 14 & 0.66\% & 22/0/0 & 97297 & 19.4 \\
R006 & Exit-charged satellite & \textbf{1.539} & \textbf{15} & \textbf{0.62\%} & 22/0/0 & 51347 & 6.9 \\
\bottomrule
\end{tabular}
\end{table}

\input{fig-cvrp-time}

Table~\ref{tab:cvrp-seven-full} summarises the results at \(100\) seconds, and Table~\ref{tab:cvrp-r006-train} in Appendix~\ref{app:extra-cvrp} gives the per-instance results. We can observe that R006 obtains the highest mean score (\(1.539\)), followed by MSTAR (\(1.478\)), CVRPSEP (\(1.446\)), and CAP (\(1.434\)). R006 also solves the most instances (\(15\) of \(22\)) and leaves the smallest mean gap (\(0.62\%\)), compared with \(14\) instances and \(0.66\%\) for CVRPSEP. Moreover, R006 spends less time in the callback than CAP and CVRPSEP (\(6.9\) seconds per run, compared with \(16.1\) and \(19.4\) seconds), even though Lean certifies the validity of every cut added by R006. However, R006 does not outperform the baselines on every instance, as CAP and CVRPSEP still perform better on eight and six of the \(22\) training instances, respectively (see Appendix~\ref{app:extra-cvrp}). 

Fig.~\ref{fig:cvrp-time} further shows the mean score of each method at different time limits. R006 obtains the highest mean score at every time limit after the first few seconds. MSTAR, CVRPSEP, and CAP follow, while COMB and HTOUR perform much worse, and HTOUR is only slightly better than the default solver.

Since R006 includes the rounded capacity cuts as a special case, its advantage over CAP may come from its satellite members, or simply from a better search for rounded capacity cuts. To separate these two effects, we run R006 without its satellite members, which account for only about \(4\%\) of the cuts added by R006, in a separate run with the same settings. This reduces the mean score of R006 from \(1.537\) to \(1.479\), compared with \(1.432\) for CAP in the same run. Thus the satellite members account for about half of the improvement of R006 over CAP, and the rest comes from how its separator finds and selects rounded capacity cuts.

\subsection{Generalisation to new instances}\label{sec:cvrp-test}

As we obtained R006 using the training instances, we now examine whether it generalises to new instances. To test generalisation to larger instances, we use the \(24\) instances in sets A and P with at least \(50\) customers. To test generalisation to a different class of instances, we also use the \(11\) instances in set B of CVRPLIB with at least \(50\) customers, in which the customers are clustered. This gives \(35\) test instances in total. We evaluate the seven methods in Table~\ref{tab:cvrp-seven-full} on these instances using the same settings as for the training instances, except for a longer cutoff time of \(1000\) seconds. Table~\ref{tab:cvrp-test-summary} summarises the results, and Table~\ref{tab:cvrp-r006-test} in Appendix~\ref{app:extra-cvrp} gives the per-instance results.

\begin{table}[tp]
\caption{Results of R006, the CVRPSEP separators, and the default solver on the \(35\) test instances, with a cutoff time of \(1000\) seconds. Score gives the mean score on the \(24\) instances in sets A and P, the \(11\) instances in set B, and all \(35\) instances. The other columns refer to all \(35\) instances and are as in Table~\ref{tab:cvrp-seven-full}.}
\label{tab:cvrp-test-summary}
\centering
\small
\begin{tabular}{@{}llrrrrrcrr@{}}
\toprule
 & & \multicolumn{3}{c}{Score} & & & & & \\
\cmidrule(lr){3-5}
Method & Cut families & A \& P & B & All & Solved & Gap & W/T/L & Cuts & Callback (s) \\
\midrule
Default & -- & 0.670 & 0.776 & 0.703 & 2 & 3.47\% & -- & -- & -- \\
CAP & Rounded capacity & 0.851 & 1.393 & 1.021 & 9 & 1.63\% & 34/1/0 & 609070 & 261.7 \\
MSTAR & Multistar & 0.935 & 1.385 & 1.077 & 9 & 1.57\% & 35/0/0 & 207920 & 44.1 \\
COMB & Strengthened comb & 0.775 & 0.862 & 0.803 & 3 & 2.89\% & 30/3/2 & 138459 & 46.8 \\
HTOUR & Hypotour & 0.672 & 0.716 & 0.686 & 1 & 3.45\% & 16/6/13 & 275150 & 56.7 \\
CVRPSEP & All four above & 0.892 & 1.399 & 1.051 & 8 & 1.53\% & 35/0/0 & 782851 & 318.0 \\
R006 & Exit-charged satellite & \textbf{0.948} & \textbf{1.457} & \textbf{1.108} & \textbf{10} & \textbf{1.46\%} & 35/0/0 & 642826 & 111.4 \\
\bottomrule
\end{tabular}
\end{table}

We can observe from Table~\ref{tab:cvrp-test-summary} that, as on the training instances, COMB, HTOUR, and the default solver perform much worse than the other four methods. Their mean scores are \(0.803\), \(0.686\), and \(0.703\), respectively, and none of them solves more than three of the \(35\) instances. We therefore focus on the three strongest baselines, namely MSTAR, CVRPSEP, and CAP. R006 obtains the highest mean score (\(1.108\)), followed by MSTAR (\(1.077\)), CVRPSEP (\(1.051\)), and CAP (\(1.021\)). It also solves the most instances (\(10\) of \(35\)) and leaves the smallest mean gap (\(1.46\%\)).

\input{fig-cvrp-test-paired}

Fig.~\ref{fig:cvrp-test-paired} further shows the score differences between R006 and CAP, MSTAR, and CVRPSEP on individual instances. R006 performs better than CAP on \(25\) instances and worse on four, better than MSTAR on \(21\) and worse on seven, and better than CVRPSEP on \(17\) and worse on nine. The two-sided Wilcoxon signed-rank test with the Holm correction for the three comparisons shows that R006 is significantly better than CAP (\(p<0.001\)) and MSTAR (\(p=0.044\)). The difference from CVRPSEP is not statistically significant (\(p=0.075\)). Note, however, that R006 achieves this performance with a single separator, whereas CVRPSEP combines four.

On the \(24\) instances in sets A and P, R006 obtains the highest mean score (\(0.948\)), followed closely by MSTAR (\(0.935\)), then CVRPSEP (\(0.892\)) and CAP (\(0.851\)). R006 performs better than CAP on \(21\) of these instances and worse only on A-n80-k10. The largest differences occur on A-n53-k7, A-n55-k9, and P-n76-k4, which both methods solve, but R006 solves much faster (see Table~\ref{tab:cvrp-r006-test}). Against MSTAR, R006 performs better on \(13\) instances and worse on five, but most of these differences are small. Against CVRPSEP, the results differ between the two sets. R006 performs better on nine of the \(12\) instances in set A and worse on one, whereas CVRPSEP performs better on five of the \(12\) instances in set P and worse on three.

On the \(11\) instances in set B, R006 also obtains the highest mean score (\(1.457\)), compared with \(1.385\) to \(1.399\) for the three baselines. In particular, R006 solves B-n57-k9 in \(420\) seconds, while no other method solves it within \(1000\) seconds. R006 performs better than the three baselines on B-n57-k7 as well, but the differences on the other instances are small.

Finally, as on the training instances, R006 spends less time in the callback than CAP and CVRPSEP (\(111.4\) seconds per run, compared with \(261.7\) and \(318.0\) seconds). Of this time, Lean certification takes only about \(11\) seconds on average, i.e., about \(10\%\), and the rest is spent mainly on searching for candidate cuts.

\section{Case Study: Maximum Edge-Disjoint Paths Problem}\label{sec:medp}

In this section, we apply NSCG to the MEDP to examine its applicability to a problem with a different structure. We first introduce the MIP formulation and its Lean model in Section~\ref{sec:medp-formulation}. We then generate five cut families, each with a separator, and evaluate their efficacy in Section~\ref{sec:medp-results}.

\subsection{Formulation}\label{sec:medp-formulation}

The MEDP is defined on a simple undirected graph \(G=(V,E)\) with a set \(\mathcal K\) of source--sink pairs, where \(s_k\) and \(t_k\) denote the source and sink of pair \(k\), respectively. The objective is to maximise the number of pairs connected by edge-disjoint paths. We use an arc-based multicommodity-flow formulation similar to that of \citet{weiner2021medp}, in which each pair is a commodity and a binary variable \(y_k\) indicates whether pair \(k\) is connected. Let \(A\) denote the set of arcs, which contains both orientations of each edge \(e\in E\), denoted by \((e,0)\) and \((e,1)\), and let \(\delta^+(v)\) and \(\delta^-(v)\) denote the sets of arcs leaving and entering vertex \(v\), respectively. Let \(x_a^k\) indicate whether the path of pair \(k\) uses arc \(a\). Setting \(b_v^k\) to \(1\) if \(v=s_k\), \(-1\) if \(v=t_k\), and \(0\) otherwise, we have
\begin{align}
\max\quad & \sum_{k\in\mathcal K} y_k \label{eq:medp-obj}\\
\text{s.t.}\quad
& \sum_{a\in\delta^+(v)}x_a^k-\sum_{a\in\delta^-(v)}x_a^k
   =b_v^k y_k && k\in\mathcal K,\ v\in V, \label{eq:medp-flow}\\
& \sum_{k\in\mathcal K}\bigl(x_{(e,0)}^k+x_{(e,1)}^k\bigr)\le1
   && e\in E, \label{eq:medp-capacity}\\
& x_a^k\in\{0,1\},\quad y_k\in\{0,1\}
   && k\in\mathcal K,\ a\in A. \label{eq:medp-domain}
\end{align}

The flow constraints \eqref{eq:medp-flow} require one unit of flow from \(s_k\) to \(t_k\) if pair \(k\) is connected, while the capacity constraints \eqref{eq:medp-capacity} ensure that each edge is used at most once, by one pair in one direction. Our Lean model follows Eqs.~\eqref{eq:medp-flow}--\eqref{eq:medp-domain}. It uses rational numbers to represent \(x\) and \(y\), and requires both to be integral. As for the CVRP, we manually review the Lean model and the solver model against this formulation before generating any cuts.

\subsection{Efficacy of the generated cut families}\label{sec:medp-results}

We use Claude Opus 5 with high reasoning effort in Claude Code to generate five cut families for the above Lean model, with a separator for each family. Table~\ref{tab:medp-summary} gives their short names, and Appendix~\ref{app:medp} provides a brief description of the families and their separators. Lean checks the complete proofs, which will also be made publicly available with the source code. Unlike the generated families for the CVRP that are mainly based on the vehicle capacity, most of the MEDP families are based on the parity of integer flows.

We evaluate the generated families on the LS(Graph) benchmark \citep{pham2012lsgraph}. As the formulation contains \(2|E||\mathcal K|\) flow variables, we use the instances on graphs with fewer than \(500\) vertices. In these instances, the number of source--sink pairs is \(10\%\), \(25\%\), or \(40\%\) of the number of vertices, as indicated by \code{com10}, \code{com25}, or \code{com40} in the instance name. After excluding the \(14\) instances that the default solver solves in less than one second, \(10\) instances remain, with between \(75\) and \(225\) vertices and between \(22\) and \(90\) pairs.

We use the same settings as in Section~\ref{sec:cvrp-first}, including the \(200\)-node limit on separation. The only change is a longer cutoff time of \(1000\) seconds, as solving the initial LP relaxation alone takes up to \(63\) seconds on these instances. We compare the same seven methods, again using the faster Lean separators described in Section~\ref{sec:execution}. As the MEDP is a maximisation problem, an unsolved run scores \((L-B)/(L-O)\), clipped to \([0,1]\), where \(B\) is its final upper bound. On seven of the \(10\) instances, the initial LP relaxation already gives the optimal objective value, i.e., \(L=O\). As every run on these instances has an upper bound equal to the optimum, we assign a score of \(1\) to an unsolved run.

Table~\ref{tab:medp-summary} summarises the results, and Table~\ref{tab:medp-seven-way} in Appendix~\ref{app:extra-medp} gives the per-instance results. As the default solver already proves optimality on seven of the \(10\) instances, most W/T/L counts reflect differences in solving time. We can observe that R004 obtains the highest mean score, increasing it from \(1.526\) for the default solver to \(1.770\). It is the only method that solves all \(10\) instances, including mesh15x15-com40-ins2, which no other method solves. R004 performs better than the default solver on six instances and worse on only one, which it solves more slowly.

\begin{table}[tp]
\caption{Results on the \(10\) MEDP instances for the default solver and the five generated separators, used individually and together, with a cutoff time of \(1000\) seconds. Gap denotes the mean gap between the final upper bound and the incumbent. W/T/L gives the number of instances on which a method scores higher than, the same as, or lower than the default solver. Cuts is the mean number of cuts added through the callback per run, and Callback is the mean time per run spent in the callback.}
\label{tab:medp-summary}
\centering
\small
\setlength{\tabcolsep}{4pt}
\begin{tabular}{@{}llrrrcrr@{}}
\toprule
Method & Cut family & Score & Solved & Gap & W/T/L & Cuts & Callback (s) \\
\midrule
Default & -- & 1.526 & 7 & 0.99\% & -- & -- & -- \\
+R001 & Rounded potential & 1.608 & 8 & 0.73\% & 3/5/2 & 0 & 1.2 \\
+R002 & Crossing parity & 1.580 & 7 & 0.99\% & 5/3/2 & 198 & 2.0 \\
+R003 & Odd-cut congestion & 1.542 & 8 & 0.48\% & 3/2/5 & 95 & 1.8 \\
+R004 & Level parity & \textbf{1.770} & \textbf{10} & \textbf{0.00\%} & 6/3/1 & 51 & 1.6 \\
+R005 & Per-commodity parity & 1.555 & 8 & 0.48\% & 3/2/5 & 100 & 3.7 \\
+All & All five & 1.734 & 9 & 0.24\% & \textbf{7}/3/0 & 258 & 2.9 \\
\bottomrule
\end{tabular}
\end{table}

R002, R003, and R005 are less effective on their own. R002 halves the total solving time on the seven instances that the default solver solves, but solves none of the other three. R003 and R005 add about twice as many cuts per run as R004 (\(95\) and \(100\), compared with \(51\)), but each performs worse than the default solver on five instances and better on only three, with mean scores close to that of the default solver. This suggests that their cuts are weak rather than rare.

R001 adds no cuts, as its separator finds no violated cut on these instances. Its results are therefore almost the same as those of the default solver, except on steinb16-com40-ins1, which R001 solves while the default solver does not. On this instance, the initial LP relaxation already gives the optimal objective value, so the difference comes from finding a better incumbent along a different search path, not from cuts.

The pooled method (+All) combines some of the strengths of R002 and R004. It solves nine instances, including two of the three that the default solver leaves open, and reduces the total solving time on the other seven by more than half. It performs better than the default solver on seven instances and never worse. However, its mean score (\(1.734\)) is lower than that of R004, mainly because it does not solve mesh15x15-com40-ins2.

The certified separators are also fast enough for the MEDP, spending on average between \(1.2\) and \(3.7\) seconds per run in Lean. R005 spends more time than the pooled method, although the latter uses all five separators, because the pooled method solves most instances faster and its callback is therefore called less often. These results show that NSCG can also be applied to a problem with a different structure from the CVRP, and that the generated cuts can help Gurobi solve more MEDP instances in less time.

\section{Conclusion}\label{sec:conclusion}

In this paper, we have developed a Neuro-Symbolic Cut Generation (NSCG) framework that combines LLM-based generation with formal verification in Lean. Starting from a Lean model of the MIP formulation, which we review manually, the LLM proposes cut families and their separators. Lean then checks that every member of a family is valid for the integer-feasible solutions of all problem instances, and that every cut returned by a separator belongs to its family and is violated by the fractional solution supplied at run time. Thus the guarantee for an accepted family or separator relies neither on the LLM recognising its own mistakes nor on tests over a finite set of instances. Lean compiles an accepted separator to C, so that it can be called directly in a solver callback. If a faster separator is needed, the search can instead be written in the language of the solver interface, and a compiled Lean function then certifies every cut it returns.

We applied NSCG to the CVRP and the MEDP. For the CVRP, most of the five generated families are related to known inequalities. For example, the first generated family R001 generalises the rounded capacity cuts, and its separator helped Gurobi solve eight of the \(22\) training instances, compared with three for the default solver. With solver feedback on these instances, the LLM then generated another family, the exit-charged satellite capacity cuts (R006). On \(35\) larger test instances, R006 obtained a higher mean score than the CVRPSEP separators, used individually or together. For the MEDP, most of the generated families are based on the parity of integer flows, and the separator of the level-parity family (R004) helped Gurobi solve all \(10\) instances, compared with seven for the default solver. These results show that NSCG can generate useful cut families for an existing MIP solver, and that solver feedback can guide the generation of a family whose separator is competitive with well-established separators designed by human experts.

We see two main directions for future work. First, we will apply NSCG to a broader range of combinatorial optimisation problems, including formulations with exponentially many variables solved by column generation, in which the cuts need to be taken into account when pricing new variables. Second, the current framework certifies the validity and violation of cuts, but not their strength or the quality of separation. We will thus extend the proof obligations to cover them. For example, a family could prove that it contains a known family, such as the rounded capacity cuts, or that some of its members define facets of the integer hull. A separator could also prove that it finds a violated member whenever one exists in a given subset of the family.

\ACKNOWLEDGMENT{This work was supported by the Australian Research Council through the Discovery Project DP250103251. Apart from using Claude Code to generate the cut families and separators in our experiments, we also used it to help write the source code and to polish the writing of this paper. We have reviewed and edited all such output and take full responsibility for the content of the paper.}

\bibliographystyle{informs2014}
\bibliography{refs}


\clearpage
\begin{APPENDICES}

\numberwithin{table}{section}
\numberwithin{figure}{section}

\numberwithin{theorem}{section}
\numberwithin{lemma}{section}
\numberwithin{corollary}{section}
\numberwithin{proposition}{section}
\numberwithin{definition}{section}
\numberwithin{remark}{section}

\section{Capacitated Vehicle Routing Problem}\label{app:cvrp-case}

In this section, we describe the generated CVRP cut families and their separators and give additional experimental results for Section~\ref{sec:cvrp}.

\subsection{Generated cut families}\label{app:cvrp}

We first describe the five cut families in Section~\ref{sec:cvrp-first} and their separators, and then R006 from Section~\ref{sec:cvrp-r006}. For each family, we give its inequality, the main idea of the validity proof, the closest inequalities in the literature, and the search performed by its separator. Lean checks the complete proofs, which we provide with the source code.

All cuts in this subsection are valid for every integer-feasible solution of the formulation in Section~\ref{sec:cvrp-formulation}. For a customer set \(S\subseteq N\), we write \(d(S)=\sum_{i\in S}d_i\), let \(\delta^-(S)\) denote the set of arcs entering \(S\), and write \(y(F)=\sum_{(i,j)\in F}y_{ij}\) for a set \(F\) of arcs. Several proofs rely on the fact that the load decreases by \(d_u\) at each customer \(u\) of a route, i.e., \(f_{au}-f_{ub}=d_u\) when \(y_{au}=y_{ub}=1\), as implied by constraints \eqref{eq:cvrp-degree}, \eqref{eq:cvrp-flow}, and \eqref{eq:cvrp-link}.

\paragraph{R001: Tail-capacity knapsack cuts.}
The arcs entering a customer set \(S\) must carry at least its demand \(d(S)\), while the linking constraints \eqref{eq:cvrp-link} limit the load on an arc \((i,j)\) with \(i\notin S\) to at most \(Q-d_i\) units. Thus the numbers \(z_i=\sum_{j\in S}y_{ij}\) of arcs that enter \(S\) from each node \(i\notin S\) satisfy \(\sum_{i\notin S}(Q-d_i)z_i\ge d(S)\), with \(z_i\le1\) for a customer and \(z_0\le K\) for the depot. A member of R001 is a triple \((S,w,r)\) for which \(\sum_{i\notin S}w_iz_i\ge r\) for every integer vector \(z\) satisfying these conditions, with the inequality
\[
 \sum_{i\notin S}\sum_{j\in S}w_iy_{ij}\ \ge\ r .
\]
R001 basically replaces the unit coefficients of a rounded capacity cut with weights that depend on the tail of each entering arc. When \(w=\mathbf 1\) and \(r=\lceil d(S)/Q\rceil\), it reduces to the rounded capacity cut \citep{lysgaard2004new}.

The separator grows customer sets in the support graph of the LP solution, beginning with each customer and repeatedly adding the customer with the largest arc values to and from the current set. For each set, it sets \(r=\lceil d(S)/Q\rceil\) and uses the weights \(w_i=\min\{1,(Q-d_i)^+/R\}\) with \(R=d(S)-(r-1)Q\), and Lean proves that these weights satisfy the membership condition. As \(w_i\le1\), each such cut dominates the rounded capacity cut for the same set. The separator returns the most violated cuts and runs in \(O(n^2)\) time. As the rule for growing the sets is heuristic, it may miss a violated member.

\paragraph{R002: Load-infeasible path cuts.}
A member of R002 is a walk \(v_0\to v_1\to\cdots\to v_{m+1}\) whose interior nodes \(v_1,\ldots,v_m\) are customers and whose total demand \(\sum_{t=0}^{m+1}d_{v_t}\) exceeds \(Q\). The corresponding inequality is
\[
 \sum_{t=0}^{m}y_{v_tv_{t+1}}\ \le\ m ,
\]
i.e., no integer solution can use all arcs of the walk. If an integer solution used all these arcs, the load would decrease by the demand of each interior customer along the walk, and the linking constraints on the first and last arcs would imply \(\sum_{t=0}^{m+1}d_{v_t}\le Q\). Note that the walk need not be simple. For example, the walk \(a\to b\to a\) yields the two-cycle cut \(y_{ab}+y_{ba}\le1\) when \(2d_a+d_b>Q\). These cuts are similar to the infeasible-path elimination constraints used in vehicle routing \citep{ascheuer2000polyhedral,kallehauge2007path}.

At a feasible LP solution, a violated walk has at most one arc with \(\bar y\le\tfrac12\). By the degree constraints, every other arc is the heaviest arc leaving its tail and the heaviest arc entering its head whenever these are customers. The separator thus joins a chain of heaviest incoming arcs, one free arc, and a chain of heaviest outgoing arcs, and checks every subwalk of the resulting walk. Hence it finds a violated walk whenever there is one with at most eight nodes on each side of its free arc, and it runs in \(O(n^2)\) time.

\paragraph{R003: Prefix-load path cuts.}
A member of R003 is a walk \(v_0\to\cdots\to v_{m+1}\) with \(m\ge1\) whose interior nodes are customers. Let \(P_0=0\), \(P_r=\sum_{s=1}^{r}d_{v_s}\) for \(r\ge1\), and \(c_t=P_{m+1}-P_t\). The corresponding inequality is
\[
 f_{v_0v_1}\ \ge\ P_{m+1}-\sum_{t=0}^{m}c_t\bigl(1-y_{v_tv_{t+1}}\bigr).
\]
It requires the load on the first arc to cover the demand of the customers that the route visits along the walk. If arc \(t\) is the first unused arc of the walk, the load on the first arc is at least \(P_t\), while the right-hand side is at most \(P_{m+1}-c_t=P_t\). If every arc of the walk is used, the load on the first arc is at least \(P_{m+1}\). Unlike the other CVRP families, R003 includes the load variables, and it strengthens the lower bounds in the linking constraints \eqref{eq:cvrp-link}, which correspond to the excluded case \(m=0\). It is related to the lifted Miller--Tucker--Zemlin constraints \citep{desrochers1991improvements,kara2004note} and to their path generalisations for the asymmetric TSP \citep{gouveia2001generalizations}, but we did not find this demand-weighted path form on the arc loads in the literature.

For each node, the separator starts from its five heaviest outgoing arcs and greedily extends the walk by at most eight nodes. At each step, it appends the node \(j\) with the largest increase \(d_j(\bar y_{v_0v_1}-\tau-(1-\bar y_{uj}))\) in the right-hand side, where \(u\) is the last node of the walk and \(\tau\) is the sum of \(1-\bar y\) over the arcs after the first. It stops when no extension increases the right-hand side and then checks every prefix of the walk. This heuristic search runs in \(O(n^2)\) time.

\paragraph{R004: Depot-return-lifted capacity cuts.}
A member of R004 is a tuple \((S,\gamma,\lambda,r)\) with \(S\subseteq N\), \(0\le\gamma<Q\), \(\gamma\le d_j\) for every customer \(j\notin S\), and \(\lambda>0\). Its inequality is
\[
 y(\delta^-(S))+\lambda\sum_{i\in S}y_{i0}\ \ge\ r ,
\]
where \(r\) must satisfy \(z+\lambda\ell\ge r\) for all integers \(z,\ell\ge0\) with \(\ell\le z\), \(\ell\le K\), and \((Q-\gamma)z+\gamma\ell\ge d(S)\). Here \(z\) is the number of arcs entering \(S\), and \(\ell\) is the number of arcs from \(S\) directly to the depot. A route that leaves \(S\) for another customer must still carry at least \(\gamma\) units for that customer, so it can bring at most \(Q-\gamma\) units into \(S\), whereas a route that returns to the depot can bring \(Q\) units. The return term thus lifts the rounded capacity cut when few routes return directly to the depot. R004 is related to the multistar and partial multistar inequalities \citep{letchford2002multistar}, which also strengthen a capacity cut with terms for the arcs around \(S\).

The separator grows customer sets with the same rule as R001 and sets \(\gamma\) to the smallest demand outside \(S\). With \(\gamma\) fixed, the smallest admissible \(z\) for each \(\ell\) forms a staircase, and the separator sweeps the facets of its lower convex hull to find the most violated member for \(S\). Lean verifies the membership condition over a finite range of \((z,\ell)\). Thus the sets are chosen heuristically, but the cut for a given set is chosen exactly.

\paragraph{R005: Load-conflict star cuts.}
A member of R005 is a triple \((u,\mathcal A,\mathcal B)\), where \(u\) is a customer, and \(\mathcal A\) and \(\mathcal B\) are nonempty sets of nodes excluding \(u\) with \(|\mathcal A|+|\mathcal B|\ge3\) and \(d_a+d_u+d_b>Q\) for every \(a\in\mathcal A\) and \(b\in\mathcal B\). The corresponding inequality is
\[
 \sum_{a\in\mathcal A}y_{au}+\sum_{b\in\mathcal B}y_{ub}\ \le\ 1 .
\]
It prevents a route from arriving at \(u\) from \(\mathcal A\) and then leaving \(u\) for \(\mathcal B\), as the demands of the three nodes exceed the vehicle capacity. Combined with the degree constraints at \(u\), this yields a clique inequality for the conflicts between arcs entering and leaving \(u\) \citep{padberg1973stable}. The condition \(|\mathcal A|+|\mathcal B|\ge3\) rules out the case of two arcs, which belongs to R002.

As the conflict condition is monotone in \(d_a\) and \(d_b\), every maximal member at \(u\) has the form \(\mathcal A=\{a\ne u:d_a>Q-d_u-\theta\}\) and \(\mathcal B=\{b\ne u:d_b\ge\theta\}\) for a demand threshold \(\theta\). The separator thus sweeps \(\theta\) over all distinct demands at each customer \(u\), which finds a most violated member at each customer. It runs in \(O(n^2D)\) time, where \(D\) is the number of distinct customer demands.

\paragraph{R006: Exit-charged satellite capacity cuts.}\label{app:r006}
We obtain this family with solver feedback in Section~\ref{sec:cvrp-r006}. A member of R006 comprises a nucleus \(S\subseteq N\), a set \(T\subseteq N\setminus S\) of satellites, an exit charge \(e\ge0\), and either the full or the single mode. In the single mode, we associate each satellite \(t\in T\) with a connector \(c(t)\in S\). For \(t\in T\) and \(v\in V\setminus\{t\}\), we define the weight of \(v\) for satellite \(t\) as
\[
 \omega_t(v)=
 \begin{cases}
 1, & v\in S \text{ in the full mode, or } v=c(t) \text{ in the single mode},\\
 -1, & v\in S\setminus\{c(t)\} \text{ in the single mode, or } v\notin S \text{ and } d_v<e,\\
 0, & \text{otherwise},
 \end{cases}
\]
where \(d_0=0\), so the depot has weight \(-1\) whenever \(e>0\). We write the satellite term in Eq.~\eqref{eq:r007-cut} as \(M_t(y)=\sum_{v\ne t}\omega_t(v)\,(y_{tv}+y_{vt})\). Let \(m=2\) in the full mode and \(m=0\) in the single mode, and let \(G(k)\) be a lower bound on the total demand of any \(k\) satellites. We require the coefficients \(a,b\ge0\) and \(r\) to satisfy
\begin{equation}
 r\ \le\ a\,(w+z')-b\,(m\,w+h)
 \label{eq:r007-knap}
\end{equation}
for all integers \(w,z',h\ge0\) with \(w+h\le|T|\), \(h\le2z'\), and \(d(S)+G(w+h)+e\,h\le Q\,z'\). For an integer solution, \(w\) counts the satellites whose two route neighbours both lie in \(S\), \(z'\) counts the arcs entering \(S\) together with these satellites, and \(h\) counts the satellites with one neighbour in \(S\) and the other outside \(S\) with demand at least \(e\). The route through each of these \(h\) satellites carries at least \(e\) units beyond the satellite's own demand across the boundary, while the \(z'\) routes must carry the demand of \(S\) and of the satellites, which gives the knapsack condition. As \(y(\delta^-(S))=w+z'\), and \(M_t\) is at most \(m\), one, and zero for the three kinds of satellites, the left-hand side of Eq.~\eqref{eq:r007-cut} is at least \(a(w+z')-b(mw+h)\ge r\). We pass each cut to the solver in an equivalent sparser form, obtained by adding multiples of the degree equations \eqref{eq:cvrp-degree} and \eqref{eq:cvrp-depot}, and Lean also proves that these forms belong to the accepted family.

To compare R006 with known inequalities, we use \(x_{ij}=y_{ij}+y_{ji}\) for the edge variables, \(\delta(S)\) for the edges with one endpoint in \(S\), \(E(S:T)\) for the edges between \(S\) and \(T\), and \(x(F)\) for the sum of \(x\) over an edge set \(F\). From the degree equations, we have \(y(\delta^-(S))=x(\delta(S))/2\), so in the full mode with \(e=0\), a member takes the form \((a/2)\,x(\delta(S))-b\,x(E(S:T))\ge r\), as in the homogeneous multistar inequalities \citep{letchford2002multistar}. The single mode differs from their partial multistar inequalities in two respects, namely each satellite has its own connector instead of a connector set shared by all satellites, and the edges between a satellite and the other customers of \(S\) also receive a coefficient. The exit charge has no counterpart in the multistar, partial multistar, generalised large multistar, or knapsack large multistar inequalities, as these contain only edges incident to the nucleus \citep{letchford2002multistar,lysgaard2004new}.

The C++ search of the generated separator is heuristic. It grows customer sets from several kinds of seeds, namely single customers, connected components of the support graph, minimum-cut sets and their complements, and sets that yielded cuts in previous calls, and then improves the best sets by local search. It scores each visited set against both its rounded capacity cut and its best satellite member. The search emits a satellite member only when the largest violation of a rounded capacity cut at the current LP solution is below \(0.2\), and it emits at most \(50\) cuts per call. As described in Section~\ref{sec:execution}, a compiled Lean function then checks each candidate and returns the cut that is added to the solver.

\subsection{Additional experimental results}\label{app:extra-cvrp}

Table~\ref{tab:a-seven-way} gives the result of each run for the seven methods in Section~\ref{sec:cvrp-first}, with a cutoff time of \(100\) seconds and separation restricted to the first \(200\) nodes.

\begin{table}[tb]
\caption{Results for individual runs of the default solver and the five generated
separators, used individually and together, on the \(22\) instances, with a cutoff
time of \(100\) seconds.
Entries in seconds give solving times, while entries in percent give final gaps
between the dual bound and the optimum. The best result in
each row is in bold, i.e., the shortest solving time if any method solves the
instance, or the smallest gap otherwise.}
\label{tab:a-seven-way}
\centering
\small
\setlength{\tabcolsep}{3.2pt}
\begin{tabular}{@{}lrrrrrrr@{}}
\toprule
Instance & Default & +R001 & +R002 & +R003 & +R004 & +R005 & +All \\
\midrule
A-n32-k5 & 1.40\% & \textbf{6.27\,s} & 2.30\% & 2.04\% & 1.53\% & 2.04\% & 6.52\,s \\
A-n33-k5 & 2.12\% & 13.03\,s & 77.29\,s & 94.60\,s & 87.29\,s & 58.58\,s & \textbf{11.59\,s} \\
A-n33-k6 & 2.29\% & \textbf{33.73\,s} & 2.16\% & 3.10\% & 2.02\% & 2.70\% & 57.01\,s \\
A-n34-k5 & 3.47\% & 75.41\,s & 3.21\% & 2.70\% & 3.73\% & 2.96\% & \textbf{72.60\,s} \\
A-n36-k5 & 3.63\% & \textbf{1.63\%} & 4.01\% & 3.88\% & 3.50\% & 3.63\% & 1.88\% \\
A-n37-k5 & 1.79\% & \textbf{11.66\,s} & 80.81\,s & 1.79\% & 67.40\,s & 2.09\% & 23.21\,s \\
A-n37-k6 & 5.16\% & \textbf{3.48\%} & 5.16\% & 5.37\% & 5.69\% & 5.16\% & 3.69\% \\
A-n38-k5 & 4.38\% & \textbf{1.23\%} & 4.79\% & 4.38\% & 3.97\% & 4.66\% & 1.51\% \\
A-n39-k5 & 4.38\% & 2.55\% & 4.62\% & 4.62\% & 4.26\% & 4.50\% & \textbf{2.07\%} \\
A-n39-k6 & 5.29\% & \textbf{1.93\%} & 5.42\% & 5.42\% & 5.17\% & 4.93\% & 2.41\% \\
A-n44-k6 & 3.52\% & 2.45\% & 3.52\% & 3.74\% & 3.52\% & 3.31\% & \textbf{2.35\%} \\
A-n45-k6 & 5.83\% & 4.13\% & 6.99\% & 5.83\% & 5.72\% & 6.36\% & \textbf{3.81\%} \\
A-n45-k7 & 4.45\% & \textbf{3.66\%} & 4.19\% & 4.28\% & 4.45\% & 4.28\% & 3.93\% \\
A-n46-k7 & 3.61\% & 2.52\% & 3.61\% & 3.39\% & 2.95\% & 3.83\% & \textbf{1.97\%} \\
A-n48-k7 & 4.29\% & \textbf{3.45\%} & 4.29\% & 5.13\% & 4.94\% & 5.03\% & 3.54\% \\
P-n22-k8 & 10.90\,s & \textbf{1.60\,s} & 22.15\,s & 10.85\,s & 13.65\,s & 9.76\,s & 3.64\,s \\
P-n23-k8 & 11.01\,s & \textbf{4.56\,s} & 10.57\,s & 15.86\,s & 7.24\,s & 15.46\,s & 5.12\,s \\
P-n40-k5 & 8.04\,s & \textbf{4.25\,s} & 11.74\,s & 16.36\,s & 11.68\,s & 10.27\,s & 16.80\,s \\
P-n45-k5 & 1.96\% & 1.96\% & 1.96\% & 2.16\% & 1.96\% & \textbf{1.76\%} & \textbf{1.76\%} \\
P-n50-k10 & 4.17\% & \textbf{3.30\%} & 4.31\% & 4.31\% & 4.02\% & 4.02\% & 3.45\% \\
P-n50-k7 & 2.17\% & \textbf{1.26\%} & 2.35\% & 2.17\% & 2.17\% & 2.17\% & 1.62\% \\
P-n50-k8 & 6.02\% & \textbf{5.39\%} & 5.86\% & 5.71\% & 6.18\% & 6.18\% & \textbf{5.39\%} \\
\bottomrule
\end{tabular}
\end{table}

We can observe from Table~\ref{tab:a-seven-way} that the pooled method outperforms all other methods on six instances, namely A-n33-k5 and A-n34-k5, which it solves fastest, and A-n39-k5, A-n44-k6, A-n45-k6, and A-n46-k7, on which it leaves the smallest gap. R001 obtains the best result on \(15\) of the other \(16\) instances, sharing it with the pooled method on P-n50-k8. The exception is P-n45-k5, on which R005 and the pooled method leave the smallest gap, while R001 does not improve on the final dual bound of the default solver.

Table~\ref{tab:cvrp-r006-train} gives the result of each run for R006, the CVRPSEP separators, and the default solver on the \(22\) training instances in Section~\ref{sec:cvrp-r006}. The cutoff time is again \(100\) seconds, but unlike in Table~\ref{tab:a-seven-way}, the separators are called at every node of the search tree.

\begin{table}[tb]
\caption{Results for individual runs of R006, the CVRPSEP separators, and the default
solver on the \(22\) training instances, with a cutoff time of \(100\) seconds. Entries in seconds give solving times, while entries in percent give final gaps
between the dual bound and the optimum. The best result in
each row is in bold, i.e., the shortest solving time if any method solves the
instance, or the smallest gap otherwise.}
\label{tab:cvrp-r006-train}
\centering
\small
\setlength{\tabcolsep}{3.2pt}
\begin{tabular}{@{}lrrrrrrr@{}}
\toprule
Instance & Default & CAP & MSTAR & COMB & HTOUR & CVRPSEP & R006 \\
\midrule
A-n32-k5 & 1.40\% & \textbf{0.36\,s} & 1.06\,s & 36.03\,s & 90.97\,s & 0.53\,s & 0.66\,s \\
A-n33-k5 & 2.12\% & \textbf{0.50\,s} & 1.49\,s & 10.92\,s & 1.81\% & 0.65\,s & 0.75\,s \\
A-n33-k6 & 2.29\% & 4.67\,s & 2.67\,s & 40.06\,s & 2.02\% & 2.79\,s & \textbf{1.84\,s} \\
A-n34-k5 & 3.47\% & \textbf{2.63\,s} & 11.09\,s & 2.06\% & 3.86\% & 12.12\,s & 5.72\,s \\
A-n36-k5 & 3.63\% & 56.79\,s & 17.07\,s & 2.00\% & 3.13\% & 32.01\,s & \textbf{10.91\,s} \\
A-n37-k5 & 1.79\% & \textbf{0.94\,s} & 1.09\,s & 20.40\,s & 1.64\% & \textbf{0.94\,s} & 1.13\,s \\
A-n37-k6 & 5.16\% & 1.37\% & 1.69\% & 4.11\% & 5.37\% & \textbf{1.05\%} & \textbf{1.05\%} \\
A-n38-k5 & 4.38\% & \textbf{13.66\,s} & 34.47\,s & 2.88\% & 4.93\% & 88.96\,s & 18.89\,s \\
A-n39-k5 & 4.38\% & 1.09\% & 36.15\,s & 2.07\% & 4.38\% & 53.91\,s & \textbf{26.83\,s} \\
A-n39-k6 & 5.29\% & 43.58\,s & 22.44\,s & 2.65\% & 4.57\% & 49.13\,s & \textbf{17.77\,s} \\
A-n44-k6 & 3.52\% & 1.60\% & 0.85\% & 2.56\% & 3.63\% & \textbf{0.64\%} & 0.85\% \\
A-n45-k6 & 5.83\% & 1.38\% & \textbf{1.06\%} & 3.28\% & 6.04\% & \textbf{1.06\%} & \textbf{1.06\%} \\
A-n45-k7 & 4.45\% & 2.44\% & 2.44\% & 3.75\% & 4.28\% & \textbf{2.27\%} & \textbf{2.27\%} \\
A-n46-k7 & 3.61\% & 6.48\,s & 15.86\,s & 2.41\% & 3.17\% & 3.69\,s & \textbf{2.45\,s} \\
A-n48-k7 & 4.29\% & \textbf{1.21\%} & 1.49\% & 3.63\% & 4.19\% & 1.40\% & 1.30\% \\
P-n22-k8 & 10.90\,s & 7.70\,s & \textbf{1.42\,s} & 18.55\,s & 25.46\,s & 7.73\,s & 1.69\,s \\
P-n23-k8 & 11.01\,s & \textbf{1.72\,s} & 2.66\,s & 12.68\,s & 12.82\,s & 2.52\,s & 6.93\,s \\
P-n40-k5 & 8.04\,s & \textbf{1.24\,s} & 1.46\,s & 2.78\,s & 13.69\,s & 1.33\,s & 1.25\,s \\
P-n45-k5 & 1.96\% & 26.35\,s & 33.79\,s & 0.78\% & 1.18\% & \textbf{17.00\,s} & 33.99\,s \\
P-n50-k10 & 4.17\% & 3.16\% & 3.31\% & 3.88\% & 3.59\% & 3.16\% & \textbf{2.87\%} \\
P-n50-k7 & 2.17\% & 1.26\% & 1.26\% & 1.80\% & 1.80\% & 0.72\% & \textbf{49.47\,s} \\
P-n50-k8 & 6.02\% & 4.44\% & 4.28\% & 5.07\% & 6.02\% & \textbf{4.12\%} & \textbf{4.12\%} \\
\bottomrule
\end{tabular}
\end{table}

We can observe from Table~\ref{tab:cvrp-r006-train} that R006 performs better than CAP on \(13\) of the \(22\) training instances and worse on eight, better than MSTAR on \(16\) and worse on three, and better than CVRPSEP on \(12\) and worse on six. The largest improvements occur on instances that R006 solves much faster than the baselines, or that only R006 solves. Compared with CAP, R006 additionally solves A-n39-k5 in \(26.8\) seconds and P-n50-k7 in \(49.5\) seconds, and reduces the solving time on A-n36-k5 from \(56.8\) to \(10.9\) seconds and on A-n39-k6 from \(43.6\) to \(17.8\) seconds. No other method solves P-n50-k7 within \(100\) seconds. R006 also solves A-n38-k5 in \(18.9\) seconds, compared with \(89.0\) seconds for CVRPSEP. On the other hand, seven of the eight losses against CAP occur on instances that both methods solve, with solving times differing by less than eight seconds, and the largest losses against CVRPSEP occur on P-n45-k5 and P-n23-k8, which CVRPSEP solves in \(17.0\) and \(2.5\) seconds, compared with \(34.0\) and \(6.9\) seconds for R006. Note that MSTAR obtains a higher mean score than CVRPSEP, although it solves the same number of instances and leaves a larger mean gap (\(0.74\%\) compared with \(0.66\%\)). This is mainly because MSTAR scores much higher than CAP and CVRPSEP on a few instances, such as A-n36-k5, A-n39-k5, and A-n39-k6.

\begin{table}[tb]
\caption{Results for individual runs of R006, the CVRPSEP separators, and the default
solver on the \(35\) test instances, with a cutoff time of \(1000\) seconds. We group the instances by set and order them by the
number of customers. Entries in seconds give solving times, while entries in percent give final gaps
between the dual bound and the optimum. The best result in
each row is in bold, i.e., the shortest solving time if any method solves the
instance, or the smallest gap otherwise.}
\label{tab:cvrp-r006-test}
\centering
\small
\setlength{\tabcolsep}{3.2pt}
\begin{tabular}{@{}lrrrrrrr@{}}
\toprule
Instance & Default & CAP & MSTAR & COMB & HTOUR & CVRPSEP & R006 \\
\midrule
A-n53-k7 & 2.57\% & 778.1\,s & \textbf{116.2\,s} & 1.78\% & 2.48\% & 0.49\% & 209.2\,s \\
A-n54-k7 & 5.57\% & 1.97\% & 1.97\% & 3.94\% & 5.06\% & \textbf{1.80\%} & \textbf{1.80\%} \\
A-n55-k9 & 3.82\% & 632.6\,s & 245.9\,s & 2.33\% & 4.01\% & 499.2\,s & \textbf{143.8\,s} \\
A-n60-k9 & 4.58\% & 1.99\% & 1.92\% & 3.99\% & 4.43\% & 1.99\% & \textbf{1.77\%} \\
A-n61-k9 & 4.84\% & 2.13\% & \textbf{2.03\%} & 3.48\% & 4.64\% & \textbf{2.03\%} & \textbf{2.03\%} \\
A-n62-k8 & 4.81\% & 2.02\% & 2.41\% & 4.04\% & 4.81\% & 2.10\% & \textbf{1.71\%} \\
A-n63-k9 & 4.02\% & 1.79\% & 1.79\% & 3.09\% & 4.08\% & 1.79\% & \textbf{1.67\%} \\
A-n63-k10 & 5.17\% & 2.44\% & 2.74\% & 4.26\% & 4.72\% & 2.59\% & \textbf{2.36\%} \\
A-n64-k9 & 3.71\% & 2.85\% & \textbf{2.78\%} & 3.64\% & 3.71\% & 2.85\% & \textbf{2.78\%} \\
A-n65-k9 & 4.34\% & 1.36\% & \textbf{0.94\%} & 2.47\% & 3.83\% & 1.19\% & 1.11\% \\
A-n69-k9 & 4.14\% & 2.85\% & 2.85\% & 3.28\% & 3.54\% & 2.50\% & \textbf{2.24\%} \\
A-n80-k10 & 3.80\% & \textbf{1.99\%} & 2.10\% & 3.52\% & 3.91\% & \textbf{1.99\%} & 2.10\% \\
\midrule
P-n51-k10 & 2.97\% & 2.56\% & 2.29\% & 2.97\% & 2.97\% & \textbf{2.16\%} & 2.43\% \\
P-n55-k7 & 2.99\% & 2.82\% & 2.11\% & 2.82\% & 2.99\% & 2.29\% & \textbf{1.41\%} \\
P-n55-k8 & 2.21\% & 2.21\% & \textbf{1.53\%} & 2.04\% & 1.87\% & 1.70\% & 1.70\% \\
P-n55-k10 & 3.89\% & 3.75\% & \textbf{3.31\%} & 3.89\% & 3.89\% & \textbf{3.31\%} & \textbf{3.31\%} \\
P-n55-k15 & 8.29\% & 7.48\% & \textbf{7.18\%} & 8.19\% & 8.39\% & 7.28\% & 7.48\% \\
P-n60-k10 & 2.96\% & 2.42\% & 2.29\% & 2.96\% & 2.69\% & 2.29\% & \textbf{2.02\%} \\
P-n60-k15 & 3.51\% & 3.00\% & \textbf{2.89\%} & 3.62\% & 3.62\% & \textbf{2.89\%} & \textbf{2.89\%} \\
P-n65-k10 & 2.78\% & 2.40\% & 2.15\% & 2.40\% & 2.15\% & \textbf{1.89\%} & 2.15\% \\
P-n70-k10 & 4.11\% & 3.51\% & 3.39\% & 3.75\% & 3.75\% & \textbf{3.14\%} & 3.27\% \\
P-n76-k4 & 0.34\% & 734.3\,s & 87.0\,s & \textbf{54.8\,s} & 0.68\% & 96.8\,s & 56.7\,s \\
P-n76-k5 & 2.39\% & \textbf{1.28\%} & 1.44\% & 1.44\% & 2.23\% & \textbf{1.28\%} & \textbf{1.28\%} \\
P-n101-k4 & 348.5\,s & 84.5\,s & 68.5\,s & 57.4\,s & 620.5\,s & \textbf{24.7\,s} & 51.1\,s \\
\midrule
B-n51-k7 & 3.20\% & \textbf{28.3\,s} & 50.2\,s & 2.23\% & 3.20\% & 54.6\,s & 69.0\,s \\
B-n52-k7 & 1.47\% & \textbf{2.2\,s} & \textbf{2.2\,s} & 0.80\% & 1.74\% & 3.2\,s & 2.3\,s \\
B-n56-k7 & 504.9\,s & 8.8\,s & 17.3\,s & 94.8\,s & 0.85\% & 4.1\,s & \textbf{3.7\,s} \\
B-n57-k7 & 5.29\% & 242.7\,s & 239.1\,s & 3.12\% & 5.72\% & 180.7\,s & \textbf{128.6\,s} \\
B-n57-k9 & 2.19\% & 0.25\% & 0.19\% & 2.06\% & 2.13\% & 0.19\% & \textbf{419.8\,s} \\
B-n63-k10 & 4.01\% & 0.47\% & 0.67\% & 2.74\% & 3.94\% & \textbf{0.27\%} & 0.47\% \\
B-n64-k9 & 2.56\% & \textbf{7.8\,s} & 36.6\,s & 2.21\% & 3.37\% & 17.4\,s & 13.8\,s \\
B-n66-k9 & 2.81\% & 0.99\% & 0.99\% & 1.90\% & 3.04\% & 1.06\% & \textbf{0.76\%} \\
B-n67-k10 & 2.04\% & 0.48\% & \textbf{0.19\%} & 2.52\% & 1.94\% & 0.48\% & 0.48\% \\
B-n68-k9 & 3.85\% & \textbf{0.94\%} & 1.02\% & 3.69\% & 3.77\% & \textbf{0.94\%} & \textbf{0.94\%} \\
B-n78-k10 & 6.22\% & 0.98\% & 1.64\% & 5.90\% & 6.55\% & \textbf{0.90\%} & 1.06\% \\
\bottomrule
\end{tabular}
\end{table}

Table~\ref{tab:cvrp-r006-test} gives the result of each run on the \(35\) test instances in Section~\ref{sec:cvrp-test}, with a cutoff time of \(1000\) seconds. We group the instances by set and use the same order as in Fig.~\ref{fig:cvrp-test-paired}.

We can observe from Table~\ref{tab:cvrp-r006-test} that R006 obtains the best result on \(19\) of the \(35\) instances, and on \(12\) of them, no other method matches it. On the four instances in sets A and P that both R006 and CAP solve, R006 solves A-n53-k7 in \(209.2\) instead of \(778.1\) seconds, A-n55-k9 in \(143.8\) instead of \(632.6\) seconds, P-n76-k4 in \(56.7\) instead of \(734.3\) seconds, and P-n101-k4 in \(51.1\) instead of \(84.5\) seconds, while CVRPSEP leaves A-n53-k7 unsolved. In set B, R006 solves B-n56-k7 and B-n57-k7 faster than CAP, but B-n51-k7 and B-n64-k9 more slowly. Of the three weaker methods, namely the default solver, COMB, and HTOUR, only COMB obtains the best result on an instance, solving P-n76-k4 in \(54.8\) seconds, compared with \(56.7\) seconds for R006. HTOUR performs worse than the default solver on \(13\) of the \(35\) instances and has a lower mean score, so, as on the training instances, it is not effective on its own.

To examine whether R006 adds anything beyond the known families discussed in Appendix~\ref{app:r006}, we run a cutting-plane loop on the LP relaxation of each of the \(57\) training and test instances with all five CVRPSEP separators, including the framed capacity separator, until none of them finds a violated cut. At this point, R006 still finds a violated cut on \(49\) instances, and adding its cuts improves the bound by more than \(0.01\) on \(45\) instances, closing \(2.9\%\) of the remaining gap on average. Without the exit charge and the single mode, R006 closes only \(0.8\%\). Note that the CVRPSEP separators are heuristic, so these results do not prove that R006 is not implied by the known families, but they show that the exit charge and the single mode strengthen the cuts in practice.

\FloatBarrier
\section{Maximum Edge-Disjoint Paths Problem}\label{app:medp-case}

In this section, we describe the generated MEDP cut families and their separators and give additional experimental results for Section~\ref{sec:medp}.

\subsection{Generated cut families}\label{app:medp}

We describe the five MEDP cut families and their separators in the same format as for the CVRP in Appendix~\ref{app:cvrp}. Lean checks the complete proofs, which we provide with the source code.

All cuts in this subsection are valid for every integer-feasible solution of the formulation in Section~\ref{sec:medp-formulation}. For a commodity \(k\) and an edge \(e\), let \(z^k_e=x^k_{(e,0)}+x^k_{(e,1)}\) denote the load of \(k\) on \(e\). For a vertex set \(S\subseteq V\), let \(\delta(S)\) denote the set of edges with exactly one endpoint in \(S\), let \(\operatorname{cross}_k(S)=\sum_{e\in\delta(S)}z^k_e\), and let \(\sigma_k(S)=1\) if \(S\) contains exactly one of \(s_k\) and \(t_k\), and \(\sigma_k(S)=0\) otherwise.

Most MEDP families rely on two facts about integer-feasible solutions. First, apart from the crossing required by its own terminals, the flow of commodity \(k\) crosses the boundary of \(S\) an even number of times, i.e., \(\operatorname{cross}_k(S)-\sigma_k(S)y_k\) is a nonnegative even integer. We obtain this by summing the flow constraints \eqref{eq:medp-flow} over \(S\). Note that this also holds when \(y_k=0\), as the formulation allows a commodity that is not connected to carry flow on cycles. Second, the capacity constraints \eqref{eq:medp-capacity} require the total load \(\sum_{k\in C}z^k_e\) of any commodity set \(C\) on an edge to be either zero or one. Several families use these two facts together with the odd-pattern inequality \citep{jeroslow1975hypercube}
\begin{equation}
 \sum_{i:g_i=1}(1-u_i)+\sum_{i:g_i=0}u_i\ \ge\ 1 ,
 \label{eq:medp-odd}
\end{equation}
which is valid whenever \(u\) is a binary vector with an even number of ones and \(g\) is a binary vector with an odd number of ones. Its left-hand side counts the coordinates in which \(u\) and \(g\) differ, and this count cannot be zero because the two vectors have different parities. For a fractional vector \(u\), we obtain the most violated pattern \(g\) by rounding each coordinate of \(u\) to the nearer of zero and one, and then flipping the coordinate closest to \(\tfrac12\) if the rounded vector has an even number of ones. We use this rounding rule in the separators of R002, R004, and R005.

\paragraph{R001: Rounded potential inequalities.}
A member of R001 comprises a commodity set \(C\), an edge set \(F\), a potential \(\varphi_k:V\to\mathbb Q\) for each \(k\in C\), a number \(d>0\), and an integer \(r\). Each potential changes by at most one across the edges of \(F\) and is constant across the other edges, \(\varphi_k(t_k)-\varphi_k(s_k)\ge d\) for every \(k\in C\), and \(|F|<(r+1)d\). The corresponding inequality is
\[
 \sum_{k\in C}y_k\ \le\ r .
\]
A connected commodity of \(C\) must increase its potential by at least \(d\), so its path uses at least \(d\) units of capacity on \(F\), whereas the edges of \(F\) provide only \(|F|\) units in total. Hence at most \(|F|/d\) commodities of \(C\) can be connected, and integrality rounds this bound down to \(r\). This reasoning follows the metric view of multicommodity flow \citep{onaga1971feasibility}, in which a potential bounds the capacity required by a set of commodities.

The separator uses truncated shortest-path distances from each source as the potentials, i.e., \(\varphi_k(v)=\min\{R,\operatorname{dist}(s_k,v)\}\) for a radius \(R\), together with \(F=E\), \(d=R\), \(r=\lfloor|E|/R\rfloor\), and the commodities with \(\operatorname{dist}(s_k,t_k)\ge R\) as \(C\). It tests every radius from \(\min\{|V|,24\}\) down to \(2\), and thus searches only a restricted part of the family. The distance computation takes \(O(|\mathcal K|(|V|+|E|))\) time, with a further \(O(|\mathcal K||E|)\) time for each radius.

\paragraph{R002: Crossing-parity inequalities.}
A member of R002 comprises a commodity \(l\), a vertex set \(S\), and a binary pattern with an odd number of ones for the loads \((z^l_e)_{e\in\delta(S)}\), extended by \(y_l\) when \(\sigma_l(S)=1\). By the parity fact above, this vector has an even number of ones, and the inequality of the member is the odd-pattern inequality \eqref{eq:medp-odd} for this vector. For example, taking \(S=\{v\}\) for a vertex \(v\) that is not a terminal of \(l\) and a pattern with a single one on an edge \(e\), we obtain \(z^l_e\le\sum_{e'\in\delta(v)\setminus\{e\}}z^l_{e'}\), i.e., commodity \(l\) cannot enter \(v\) along \(e\) without leaving it along another edge.

For each commodity, the separator considers up to \(12\) singleton sets drawn from its two terminals and the support of its flow, and checks the rounded pattern and its cheapest parity corrections. As it considers only singleton sets, this search is heuristic, and it runs in \(O(|\mathcal K||E|)\) time.

\paragraph{R003: Odd-cut congestion inequalities.}
A member of R003 is a triple \((S,C,q)\) with \(S\subseteq V\), \(C\subseteq\mathcal K\), \(|C|\ge2\), and an integer \(q\) with \(|\delta(S)|\le2q+1\). Its inequality is
\[
 \sum_{k\in C}\bigl(\operatorname{cross}_k(S)-\sigma_k(S)\,y_k\bigr)\ \le\ 2q .
\]
By the parity fact, every term on the left-hand side is a nonnegative even integer, while the commodities of \(C\) together use at most \(|\delta(S)|\le2q+1\) units of capacity on the cut. The left-hand side is therefore an even number no larger than \(2q+1\), i.e., at most \(2q\). Unlike R002, R003 links the parities of several commodities through their shared capacity. With \(q=\lfloor|\delta(S)|/2\rfloor\), it can be violated only when \(|\delta(S)|\) is odd and the total load on \(\delta(S)\) exceeds \(|\delta(S)|-1\).

The separator ranks single vertices, the two endpoints of an edge, and greedily grown sets by an upper bound on the violation, given by the total load on \(\delta(S)\) minus \(2\lfloor|\delta(S)|/2\rfloor\). For each retained set, it takes \(C\) to be the commodities whose terms on the left-hand side are positive, which gives the most violated member for this set. This search is heuristic and runs in \(O(|\mathcal K||E|)\) time.

\paragraph{R004: Level-parity inequalities.}
A member of R004 comprises an integer potential \(\varphi:V\to\mathbb Z\) that changes by at most one across every edge, a commodity set \(C\) with \(|C|\ge2\), and a binary pattern. Let \(F\) be the nonempty set of edges whose endpoints lie on consecutive levels of \(\varphi\), let \(L_e=\sum_{k\in C}z^k_e\), and let \(C_1\) be the commodities of \(C\) whose terminals have an odd difference in \(\varphi\). The pattern has an odd number of ones and is defined on \(F\) and \(C_1\), which gives the odd-pattern inequality \eqref{eq:medp-odd} for the vector \(((L_e)_{e\in F},(y_k)_{k\in C_1})\). By telescoping the flow constraints against \(\varphi\), we can show that this vector has an even number of ones. Note that using levels does not make the family more general. Let \(S=\{v\in V:\varphi(v)\text{ is odd}\}\). Since \(\varphi\) changes by at most one across every edge, an edge connects consecutive levels if and only if its endpoints have different parities, i.e., \(F=\delta(S)\), and similarly \(C_1=\{k\in C:\sigma_k(S)=1\}\). Hence every member of R004 is an odd-pattern inequality on the total loads of \(C\) across a single cut \(\delta(S)\), and the potential serves only to describe \(S\). R004 excludes the pattern that assigns one to every edge of \(\delta(S)\) and zero to every commodity of \(C_1\), as R003 covers this pattern, and thus uses the remaining odd patterns.

The separator tests three kinds of potentials, namely the indicators of a single vertex and of the two endpoints of an edge, and the distance layers \(\varphi=\min\{\operatorname{dist}(v,\cdot),2\}\). Thus \(S\) is a single vertex, the two endpoints of an edge, or the neighbours of a vertex. It uses \(C=\mathcal K\), or \(\mathcal K\) without one commodity with fractional \(y\), together with the above rounding rule. This search is heuristic and runs in \(O(|\mathcal K||E|)\) time.

\paragraph{R005: Per-commodity boundary parity cuts.}
A member of R005 comprises a commodity set \(C\) with \(|C|\ge2\) and a separate vertex set \(S_k\) for each \(k\in C\), and it counts the load of commodity \(k\) on edge \(e\) only when \(e\in\delta(S_k)\), i.e., \(A_e=\sum_{k\in C:\,e\in\delta(S_k)}z^k_e\). Let \(C_1=\{k\in C:\sigma_k(S_k)=1\}\). For a pattern \((g,h)\) on \(E\) and \(C_1\) with an odd number of ones, the inequality is
\[
 \sum_{e:g_e=1}(1-A_e)+\sum_{e:g_e=0}A_e
 +\sum_{k\in C_1:\,h_k=1}(1-y_k)+\sum_{k\in C_1:\,h_k=0}y_k\ \ge\ 1 .
\]
The parity fact for each commodity, together with the capacity constraints, implies that the vector \(((A_e)_{e\in E},(y_k)_{k\in C_1})\) is binary and has an even number of ones. The family also requires that every edge with \(g_e=1\) is charged by some commodity, and that two commodities of \(C\) have incomparable boundaries \(\delta(S_k)\), which excludes the members of R002 to R004.

The separator fixes \(C=\mathcal K\) and searches over the sets \(S_k\). Starting from a few assignments in which every commodity uses the same vertex or its own source or sink, it repeatedly assigns each commodity the candidate set closest to an odd pattern, chosen from a pool of single vertices and the two endpoints of an edge. As the resulting assignment often gives every commodity the same boundary, it also tests assignments that move a single commodity to another set. This heuristic search runs in \(O(|\mathcal K||E|)\) time for a fixed number of sweeps.

\subsection{Additional experimental results}\label{app:extra-medp}

Table~\ref{tab:medp-seven-way} gives the result of each run for the seven methods in Section~\ref{sec:medp-results}, with a cutoff time of \(1000\) seconds and separation restricted to the first \(200\) nodes.

\begin{table}[tb]
\caption{Results for individual runs of the default solver and the five generated
separators, used individually and together, on the \(10\) MEDP instances, with a
cutoff time of \(1000\) seconds. Entries in seconds give solving times, while
entries in percent give final gaps between the upper bound and the incumbent.
The shortest solving time in each row is in bold.}
\label{tab:medp-seven-way}
\centering
\small
\setlength{\tabcolsep}{3.2pt}
\begin{tabular}{@{}lrrrrrrr@{}}
\toprule
Instance & Default & +R001 & +R002 & +R003 & +R004 & +R005 & +All \\
\midrule
mesh15x15-com10-ins2 & 4.24\,s & 4.30\,s & \textbf{2.62\,s} & 10.91\,s & 4.30\,s & 5.42\,s & 3.65\,s \\
mesh15x15-com25-ins1 & 241.67\,s & 245.11\,s & \textbf{168.56\,s} & 377.01\,s & 659.72\,s & 650.39\,s & 186.40\,s \\
mesh15x15-com25-ins2 & 674.02\,s & 671.17\,s & 222.98\,s & 747.54\,s & \textbf{138.57\,s} & 815.04\,s & 143.04\,s \\
mesh15x15-com40-ins1 & 2.44\% & 2.44\% & 2.44\% & 2.44\% & 414.80\,s & 2.44\% & \textbf{251.40\,s} \\
mesh15x15-com40-ins2 & 4.88\% & 4.88\% & 4.88\% & 2.38\% & \textbf{788.36\,s} & 2.38\% & 2.38\% \\
planar-n100-com40-ins1 & 27.17\,s & 27.85\,s & 35.15\,s & 30.95\,s & \textbf{6.43\,s} & 36.75\,s & 6.95\,s \\
planar-n200-com25-ins1 & 61.60\,s & 61.73\,s & 41.93\,s & 31.62\,s & 45.83\,s & \textbf{18.47\,s} & 44.54\,s \\
planar-n200-com40-ins1 & 58.47\,s & 57.75\,s & 57.91\,s & \textbf{57.27\,s} & 58.20\,s & 57.86\,s & 58.39\,s \\
steinb10-com40-ins1 & 1.17\,s & 1.17\,s & 2.49\,s & 3.06\,s & 1.21\,s & 2.21\,s & \textbf{0.85\,s} \\
steinb16-com40-ins1 & 2.56\% & 188.47\,s & 2.56\% & 653.92\,s & \textbf{180.51\,s} & 194.49\,s & 302.78\,s \\
\bottomrule
\end{tabular}
\end{table}

We can observe from Table~\ref{tab:medp-seven-way} that R004 takes much longer than the default solver on mesh15x15-com25-ins1 (\(659.72\) compared with \(241.67\) seconds), as it explores \(204\) rather than \(42\) nodes. On this instance, R002 is the fastest method, and the pooled method solves it in \(186.40\) seconds. On mesh15x15-com40-ins1, the default solver reaches the cutoff time with an upper bound of \(42\) and an incumbent of \(41\), whereas the pooled method proves the optimum of \(42\) at the root node in \(251.40\) seconds, faster than R004. On the two mesh15x15-com25 instances, the pooled method also explores fewer nodes than the default solver, namely \(27\) and \(5\) nodes, compared with \(42\) and \(108\).

\end{APPENDICES}

\end{document}

%% file: fig-overview.tex
\begin{figure}[tp]
\centering
\colorlet{nscgHuman}{violet!70!black}
\colorlet{nscgLLM}{orange!85!black}
\colorlet{nscgLean}{teal!75!black}
\colorlet{nscgSolver}{blue!70!black}
\begin{adjustbox}{max width=\linewidth}
\begin{tikzpicture}[
  font=\footnotesize,
  >={Stealth[length=2mm]},
  box/.style={draw, align=center, inner sep=3pt, minimum height=10mm},
  human/.style={box, draw=nscgHuman, fill=nscgHuman!12},
  llm/.style={box, draw=nscgLLM, fill=nscgLLM!12, rounded corners=3pt},
  lean/.style={box, draw=nscgLean, fill=nscgLean!12, double, double distance=0.8pt},
  solver/.style={box, draw=nscgSolver, fill=nscgSolver!10},
  lab/.style={font=\scriptsize},
  panel/.style={draw=black!25, fill=black!3, rounded corners=4pt, inner sep=6pt},
  title/.style={anchor=south west, font=\footnotesize\bfseries, inner sep=1pt, text depth=0.25ex},
  swatch/.style={minimum width=4mm, minimum height=2.5mm, inner sep=0pt, anchor=west},
]

\node[human, text width=2.3cm] (H1) at (1.5,0)
  {Encode MIP in Lean;\\ review};
\node[llm, text width=2.3cm] (L2) at (5.25,0)
  {Cut family: $\mathcal M$,\\ $\mu\mapsto(a^\mu,\beta^\mu)$,\\ validity proof};
\node[lean, text width=2.45cm] (V2) at (8.4,0)
  {Type check $+$\\ dependency audit};
\node[llm, text width=2.75cm] (L3) at (12.15,0)
  {Separator:\\ \mbox{$\bar{x}\mapsto\mu_1,\mu_2,\ldots\in\mathcal M$,}\\ violation proof};
\node[lean, text width=2.45cm] (V3) at (15.5,0)
  {Type check $+$\\ dependency audit};

\draw[->] (H1) -- node[lab, above] {freeze} (L2);
\draw[->] (L2) -- (V2);
\draw[->] (V2) -- node[lab, above] {freeze} (L3);
\draw[->] (L3) -- (V3);
\draw[->, dashed] ($(V2.south)+(-0.4,0)$) to[out=-90, in=-90, looseness=0.6]
  node[lab, pos=0.5, fill=black!3, inner sep=2.5pt] (rej2) {reject} ($(L2.south)+(0.4,0)$);
\draw[->, dashed] ($(V3.south)+(-0.4,0)$) to[out=-90, in=-90, looseness=0.6]
  node[lab, pos=0.5, fill=black!3, inner sep=2.5pt] (rej3) {reject} ($(L3.south)+(0.4,0)$);

\node[lean, text width=2.5cm] (A) at (15.5,-2.9)
  {Compiled Lean\\ separator\\[-1pt]
   {\scriptsize\itshape certified}};
\node[solver, text width=2.4cm] (C) at (8.1,-2.9)
  {Solver adapter\\[-1pt] {\scriptsize\itshape round $\bar{x}$; re-check}};
\node[solver, text width=2.6cm] (D) at (1.5,-2.9)
  {MIP solver\\[-1pt] {\scriptsize\itshape callback}};

\draw[->] ($(V3.south)+(0.55,0)$) --
  node[lab, right, pos=0.72] {compile} ($(A.north)+(0.55,0)$);
\draw[->] ($(A.west)+(0,0.18)$) --
  node[lab, above] {violated cuts} ($(C.east)+(0,0.18)$);
\draw[->] ($(C.east)+(0,-0.18)$) --
  node[lab, below] {instance data, rounded $\bar{x}$} ($(A.west)+(0,-0.18)$);
\draw[->] ($(C.west)+(0,0.18)$) --
  node[lab, above] {cuts above tolerance} ($(D.east)+(0,0.18)$);
\draw[->] ($(D.east)+(0,-0.18)$) --
  node[lab, below] {LP solution $\bar{x}$} ($(C.west)+(0,-0.18)$);
\draw[black!45, densely dotted] ($(H1.south)+(0.9,0)$) --
  node[lab, right, align=left, pos=0.67] {compared\\ manually}
  ($(D.north)+(0.9,0)$);

\begin{scope}[on background layer]
  \node[panel, fit=(H1)(H1 |- L2.north)(H1 |- rej2.south)(D.west |- H1)] (P1) {};
  \node[panel, fit=(L2)(V2)(rej2)] (P2) {};
  \node[panel, fit=(L3)(V3)(rej3)(A.east |- V3)] (P3) {};
  \node[panel, fit=(A)(C)(D)] (P4) {};
\end{scope}
\node[title] at (P1.north west) {1\enspace Formulation};
\node[title] at (P2.north west) {2\enspace Cut family};
\node[title] at (P3.north west) {3\enspace Separator};
\node[title] at (P4.north west) {4\enspace Execution};

\node[human, swatch] (s1) at ($(P4.south west)+(0.25,-0.45)$) {};
\node[lab, anchor=west] (t1) at ($(s1.east)+(0.1,0)$) {human: specify and review};
\node[llm, swatch] (s2) at ($(t1.east)+(0.6,0)$) {};
\node[lab, anchor=west] (t2) at ($(s2.east)+(0.1,0)$) {LLM: propose};
\node[lean, swatch] (s3) at ($(t2.east)+(0.6,0)$) {};
\node[lab, anchor=west] (t3) at ($(s3.east)+(0.1,0)$) {Lean: verify};
\node[solver, swatch] (s4) at ($(t3.east)+(0.6,0)$) {};
\node[lab, anchor=west] at ($(s4.east)+(0.1,0)$) {solver: execute};

\end{tikzpicture}
\end{adjustbox}
\caption{Overview of the NSCG framework. A human encodes the MIP formulation in Lean, reviews it, and freezes it. The LLM then generates a cut family and, after this family is accepted and frozen, a separator. Lean rejects a cut family or separator if its proof does not type-check or pass the dependency audit. The accepted separator is compiled to C and connected to the MIP solver through an adapter. Since the separator is defined for any LP solution $\bar{x}$, Lean checks its proof once, and the compiled separator receives $\bar{x}$ from the MIP solver at run time.}
\label{fig:overview}
\end{figure}
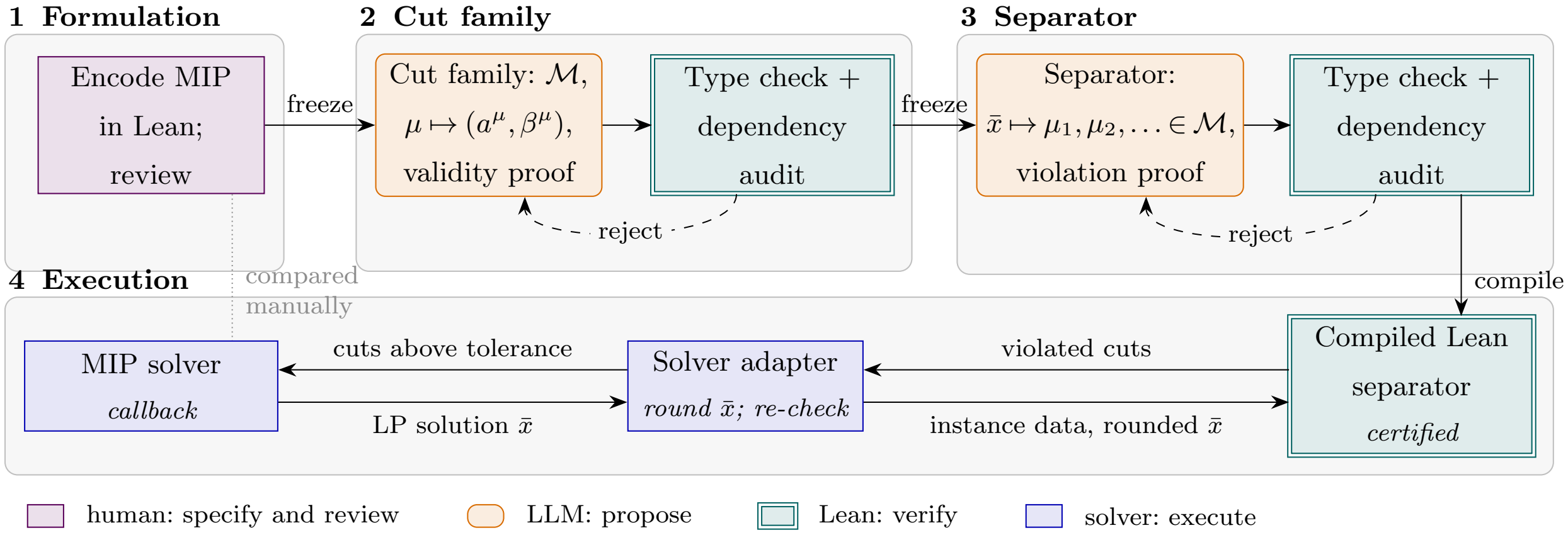

%% file: fig-cvrp-time.tex
\begin{figure}[tp]
\centering
\definecolor{cR006}{HTML}{2A78D6}\definecolor{cCVRPSEP}{HTML}{222222}\definecolor{cCAP}{HTML}{EDA100}%
\definecolor{cCOMB}{HTML}{1BAF7A}\definecolor{cHTOUR}{HTML}{E87BA4}\definecolor{cMSTAR}{HTML}{008300}%
\definecolor{cGurobi}{HTML}{6F6E69}\definecolor{cBetter}{HTML}{2A78D6}\definecolor{cWorse}{HTML}{E34948}%
\begin{tikzpicture}
\begin{axis}[width=0.66\linewidth, height=6.4cm, xmin=0, xmax=100, ymin=0.4, ymax=1.6,
  xtick={0,20,40,60,80,100}, ytick={0.4,0.6,...,1.6}, yticklabel style={/pgf/number format/fixed, /pgf/number format/precision=1},
  xlabel={Cutoff time \(t\) (seconds)}, ylabel={Mean score}, label style={font=\small}, tick label style={font=\footnotesize},
  grid=major, grid style={gray!18}, axis line style={gray!60}, tick style={gray!60},
  legend style={at={(1.03,1)}, anchor=north west, draw=none, font=\footnotesize, row sep=1pt}, legend cell align=left]
\addplot[color=cR006, very thick, mark=*, mark repeat=10, mark phase=10, mark size=1.6pt, mark options={solid}] coordinates {(1,0.8619) (2,0.9594) (3,1.0232) (4,1.0602) (5,1.0915) (6,1.1109) (7,1.1354) (8,1.1536) (9,1.1706) (10,1.1889) (11,1.2018) (12,1.2137) (13,1.2241) (14,1.2325) (15,1.2449) (16,1.2513) (17,1.2568) (18,1.2657) (19,1.2746) (20,1.2854) (21,1.2929) (22,1.2998) (23,1.3065) (24,1.3123) (25,1.3267) (26,1.3316) (27,1.3391) (28,1.3464) (29,1.3518) (30,1.3603) (31,1.3651) (32,1.3703) (33,1.3744) (34,1.3827) (35,1.3895) (36,1.3942) (37,1.3987) (38,1.4039) (39,1.4087) (40,1.4137) (41,1.4173) (42,1.4207) (43,1.4240) (44,1.4272) (45,1.4322) (46,1.4355) (47,1.4383) (48,1.4409) (49,1.4434) (50,1.4510) (51,1.4542) (52,1.4573) (53,1.4603) (54,1.4635) (55,1.4675) (56,1.4702) (57,1.4727) (58,1.4752) (59,1.4781) (60,1.4808) (61,1.4830) (62,1.4852) (63,1.4873) (64,1.4893) (65,1.4921) (66,1.4940) (67,1.4959) (68,1.4977) (69,1.4994) (70,1.5011) (71,1.5028) (72,1.5044) (73,1.5059) (74,1.5074) (75,1.5094) (76,1.5108) (77,1.5122) (78,1.5136) (79,1.5149) (80,1.5170) (81,1.5183) (82,1.5200) (83,1.5212) (84,1.5223) (85,1.5235) (86,1.5246) (87,1.5257) (88,1.5268) (89,1.5278) (90,1.5293) (91,1.5303) (92,1.5313) (93,1.5322) (94,1.5332) (95,1.5345) (96,1.5353) (97,1.5362) (98,1.5371) (99,1.5379) (100,1.5392)};
\addlegendentry{R006 (1.539)}
\addplot[color=cMSTAR, thick, mark=square*, mark repeat=10, mark phase=10, mark size=1.6pt, mark options={solid}] coordinates {(1,0.7497) (2,0.8814) (3,0.9571) (4,1.0027) (5,1.0399) (6,1.0594) (7,1.0739) (8,1.0855) (9,1.0944) (10,1.1120) (11,1.1169) (12,1.1272) (13,1.1355) (14,1.1421) (15,1.1645) (16,1.1705) (17,1.1770) (18,1.1900) (19,1.2004) (20,1.2178) (21,1.2238) (22,1.2293) (23,1.2385) (24,1.2450) (25,1.2566) (26,1.2629) (27,1.2680) (28,1.2739) (29,1.2790) (30,1.2866) (31,1.2905) (32,1.2944) (33,1.2977) (34,1.3047) (35,1.3139) (36,1.3192) (37,1.3268) (38,1.3327) (39,1.3384) (40,1.3450) (41,1.3501) (42,1.3549) (43,1.3595) (44,1.3639) (45,1.3695) (46,1.3736) (47,1.3774) (48,1.3811) (49,1.3846) (50,1.3898) (51,1.3931) (52,1.3962) (53,1.3992) (54,1.4021) (55,1.4049) (56,1.4076) (57,1.4102) (58,1.4127) (59,1.4151) (60,1.4175) (61,1.4198) (62,1.4220) (63,1.4241) (64,1.4261) (65,1.4285) (66,1.4304) (67,1.4323) (68,1.4341) (69,1.4359) (70,1.4376) (71,1.4393) (72,1.4409) (73,1.4425) (74,1.4440) (75,1.4459) (76,1.4474) (77,1.4488) (78,1.4502) (79,1.4516) (80,1.4545) (81,1.4558) (82,1.4570) (83,1.4583) (84,1.4595) (85,1.4614) (86,1.4625) (87,1.4647) (88,1.4658) (89,1.4673) (90,1.4683) (91,1.4693) (92,1.4703) (93,1.4717) (94,1.4727) (95,1.4740) (96,1.4749) (97,1.4758) (98,1.4766) (99,1.4775) (100,1.4783)};
\addlegendentry{MSTAR (1.478)}
\addplot[color=cCVRPSEP, thick, mark=triangle*, mark repeat=10, mark phase=10, mark size=1.6pt, mark options={solid}] coordinates {(1,0.8921) (2,0.9578) (3,1.0088) (4,1.0469) (5,1.0787) (6,1.0976) (7,1.1114) (8,1.1278) (9,1.1409) (10,1.1556) (11,1.1640) (12,1.1709) (13,1.1835) (14,1.1916) (15,1.2028) (16,1.2089) (17,1.2170) (18,1.2243) (19,1.2309) (20,1.2422) (21,1.2476) (22,1.2524) (23,1.2574) (24,1.2615) (25,1.2706) (26,1.2740) (27,1.2772) (28,1.2810) (29,1.2837) (30,1.2913) (31,1.2937) (32,1.2960) (33,1.3005) (34,1.3038) (35,1.3095) (36,1.3124) (37,1.3156) (38,1.3182) (39,1.3207) (40,1.3259) (41,1.3281) (42,1.3303) (43,1.3323) (44,1.3343) (45,1.3382) (46,1.3400) (47,1.3417) (48,1.3434) (49,1.3450) (50,1.3515) (51,1.3539) (52,1.3561) (53,1.3582) (54,1.3618) (55,1.3647) (56,1.3674) (57,1.3700) (58,1.3725) (59,1.3750) (60,1.3774) (61,1.3796) (62,1.3819) (63,1.3840) (64,1.3861) (65,1.3899) (66,1.3919) (67,1.3938) (68,1.3956) (69,1.3974) (70,1.3991) (71,1.4008) (72,1.4025) (73,1.4041) (74,1.4056) (75,1.4088) (76,1.4103) (77,1.4117) (78,1.4131) (79,1.4145) (80,1.4166) (81,1.4179) (82,1.4192) (83,1.4204) (84,1.4216) (85,1.4246) (86,1.4258) (87,1.4269) (88,1.4280) (89,1.4298) (90,1.4314) (91,1.4329) (92,1.4344) (93,1.4362) (94,1.4376) (95,1.4393) (96,1.4406) (97,1.4420) (98,1.4433) (99,1.4446) (100,1.4463)};
\addlegendentry{CVRPSEP (1.446)}
\addplot[color=cCAP, thick, mark=diamond*, mark repeat=10, mark phase=10, mark size=1.6pt, mark options={solid}] coordinates {(1,0.8748) (2,0.9596) (3,1.0053) (4,1.0345) (5,1.0620) (6,1.0802) (7,1.0980) (8,1.1195) (9,1.1361) (10,1.1568) (11,1.1677) (12,1.1773) (13,1.1849) (14,1.1944) (15,1.2127) (16,1.2210) (17,1.2285) (18,1.2344) (19,1.2401) (20,1.2535) (21,1.2578) (22,1.2621) (23,1.2657) (24,1.2690) (25,1.2796) (26,1.2824) (27,1.2884) (28,1.2924) (29,1.2961) (30,1.3019) (31,1.3051) (32,1.3082) (33,1.3110) (34,1.3137) (35,1.3166) (36,1.3190) (37,1.3213) (38,1.3234) (39,1.3258) (40,1.3291) (41,1.3309) (42,1.3327) (43,1.3343) (44,1.3379) (45,1.3424) (46,1.3448) (47,1.3472) (48,1.3494) (49,1.3515) (50,1.3548) (51,1.3568) (52,1.3592) (53,1.3610) (54,1.3627) (55,1.3658) (56,1.3674) (57,1.3703) (58,1.3725) (59,1.3748) (60,1.3783) (61,1.3804) (62,1.3824) (63,1.3847) (64,1.3866) (65,1.3884) (66,1.3902) (67,1.3919) (68,1.3936) (69,1.3952) (70,1.3984) (71,1.4000) (72,1.4014) (73,1.4029) (74,1.4043) (75,1.4061) (76,1.4074) (77,1.4087) (78,1.4099) (79,1.4112) (80,1.4124) (81,1.4135) (82,1.4147) (83,1.4158) (84,1.4169) (85,1.4187) (86,1.4197) (87,1.4207) (88,1.4217) (89,1.4232) (90,1.4242) (91,1.4251) (92,1.4260) (93,1.4269) (94,1.4277) (95,1.4290) (96,1.4298) (97,1.4306) (98,1.4314) (99,1.4322) (100,1.4337)};
\addlegendentry{CAP (1.434)}
\addplot[color=cCOMB, thick, mark=pentagon*, mark repeat=10, mark phase=10, mark size=1.6pt, mark options={solid}] coordinates {(1,0.6128) (2,0.6314) (3,0.6397) (4,0.6519) (5,0.6882) (6,0.6924) (7,0.6954) (8,0.6977) (9,0.7032) (10,0.7381) (11,0.7424) (12,0.7476) (13,0.7601) (14,0.7667) (15,0.7914) (16,0.7964) (17,0.8017) (18,0.8056) (19,0.8149) (20,0.8404) (21,0.8485) (22,0.8549) (23,0.8608) (24,0.8662) (25,0.8835) (26,0.8888) (27,0.8935) (28,0.8979) (29,0.9015) (30,0.9106) (31,0.9138) (32,0.9168) (33,0.9196) (34,0.9230) (35,0.9335) (36,0.9359) (37,0.9412) (38,0.9444) (39,0.9476) (40,0.9548) (41,0.9592) (42,0.9629) (43,0.9665) (44,0.9703) (45,0.9792) (46,0.9823) (47,0.9853) (48,0.9881) (49,0.9909) (50,0.9955) (51,0.9980) (52,1.0004) (53,1.0028) (54,1.0050) (55,1.0081) (56,1.0106) (57,1.0126) (58,1.0145) (59,1.0164) (60,1.0211) (61,1.0228) (62,1.0245) (63,1.0262) (64,1.0278) (65,1.0309) (66,1.0324) (67,1.0338) (68,1.0352) (69,1.0366) (70,1.0396) (71,1.0409) (72,1.0422) (73,1.0434) (74,1.0446) (75,1.0471) (76,1.0482) (77,1.0493) (78,1.0504) (79,1.0514) (80,1.0534) (81,1.0543) (82,1.0553) (83,1.0563) (84,1.0572) (85,1.0608) (86,1.0617) (87,1.0626) (88,1.0634) (89,1.0642) (90,1.0659) (91,1.0666) (92,1.0674) (93,1.0682) (94,1.0689) (95,1.0708) (96,1.0715) (97,1.0722) (98,1.0729) (99,1.0735) (100,1.0760)};
\addlegendentry{COMB (1.076)}
\addplot[color=cHTOUR, thick, mark=x, mark repeat=10, mark phase=10, mark size=1.6pt, mark options={solid}] coordinates {(1,0.5064) (2,0.5166) (3,0.5188) (4,0.5217) (5,0.5578) (6,0.5578) (7,0.5607) (8,0.5637) (9,0.5665) (10,0.5997) (11,0.5997) (12,0.5997) (13,0.6121) (14,0.6216) (15,0.6496) (16,0.6554) (17,0.6615) (18,0.6657) (19,0.6693) (20,0.6956) (21,0.6984) (22,0.7015) (23,0.7052) (24,0.7074) (25,0.7225) (26,0.7273) (27,0.7307) (28,0.7338) (29,0.7372) (30,0.7481) (31,0.7507) (32,0.7530) (33,0.7553) (34,0.7577) (35,0.7639) (36,0.7662) (37,0.7679) (38,0.7696) (39,0.7712) (40,0.7754) (41,0.7768) (42,0.7782) (43,0.7795) (44,0.7812) (45,0.7865) (46,0.7877) (47,0.7888) (48,0.7898) (49,0.7908) (50,0.7936) (51,0.7945) (52,0.7954) (53,0.7963) (54,0.7971) (55,0.8002) (56,0.8010) (57,0.8018) (58,0.8028) (59,0.8035) (60,0.8056) (61,0.8062) (62,0.8069) (63,0.8075) (64,0.8080) (65,0.8113) (66,0.8118) (67,0.8124) (68,0.8129) (69,0.8134) (70,0.8148) (71,0.8153) (72,0.8157) (73,0.8162) (74,0.8166) (75,0.8216) (76,0.8220) (77,0.8224) (78,0.8228) (79,0.8232) (80,0.8279) (81,0.8283) (82,0.8286) (83,0.8290) (84,0.8293) (85,0.8328) (86,0.8331) (87,0.8334) (88,0.8337) (89,0.8340) (90,0.8387) (91,0.8404) (92,0.8412) (93,0.8420) (94,0.8427) (95,0.8463) (96,0.8476) (97,0.8483) (98,0.8490) (99,0.8497) (100,0.8548)};
\addlegendentry{HTOUR (0.855)}
\addplot[color=cGurobi, thick, dashed, no markers] coordinates {(1,0.4677) (2,0.4684) (3,0.4739) (4,0.4792) (5,0.5271) (6,0.5317) (7,0.5348) (8,0.5386) (9,0.5576) (10,0.6117) (11,0.6205) (12,0.6381) (13,0.6471) (14,0.6560) (15,0.6836) (16,0.6900) (17,0.6950) (18,0.6999) (19,0.7038) (20,0.7201) (21,0.7242) (22,0.7272) (23,0.7298) (24,0.7323) (25,0.7424) (26,0.7445) (27,0.7464) (28,0.7486) (29,0.7506) (30,0.7575) (31,0.7590) (32,0.7604) (33,0.7623) (34,0.7635) (35,0.7715) (36,0.7726) (37,0.7736) (38,0.7751) (39,0.7760) (40,0.7822) (41,0.7831) (42,0.7839) (43,0.7846) (44,0.7861) (45,0.7910) (46,0.7917) (47,0.7923) (48,0.7929) (49,0.7935) (50,0.7964) (51,0.7970) (52,0.7975) (53,0.7980) (54,0.7985) (55,0.8018) (56,0.8023) (57,0.8027) (58,0.8031) (59,0.8035) (60,0.8068) (61,0.8072) (62,0.8076) (63,0.8079) (64,0.8086) (65,0.8105) (66,0.8108) (67,0.8111) (68,0.8114) (69,0.8117) (70,0.8139) (71,0.8142) (72,0.8145) (73,0.8147) (74,0.8150) (75,0.8167) (76,0.8169) (77,0.8171) (78,0.8174) (79,0.8176) (80,0.8224) (81,0.8226) (82,0.8228) (83,0.8230) (84,0.8232) (85,0.8268) (86,0.8269) (87,0.8271) (88,0.8273) (89,0.8275) (90,0.8316) (91,0.8318) (92,0.8327) (93,0.8328) (94,0.8330) (95,0.8367) (96,0.8369) (97,0.8370) (98,0.8372) (99,0.8373) (100,0.8399)};
\addlegendentry{Default (0.840)}
\end{axis}
\end{tikzpicture}
\caption{Mean scores of R006, the state-of-the-art CVRPSEP separators, and the
default solver on the \(22\) training instances as a function of the cutoff
time \(t\). Parentheses give the mean score at \(t=100\) seconds.}
\label{fig:cvrp-time}
\end{figure}
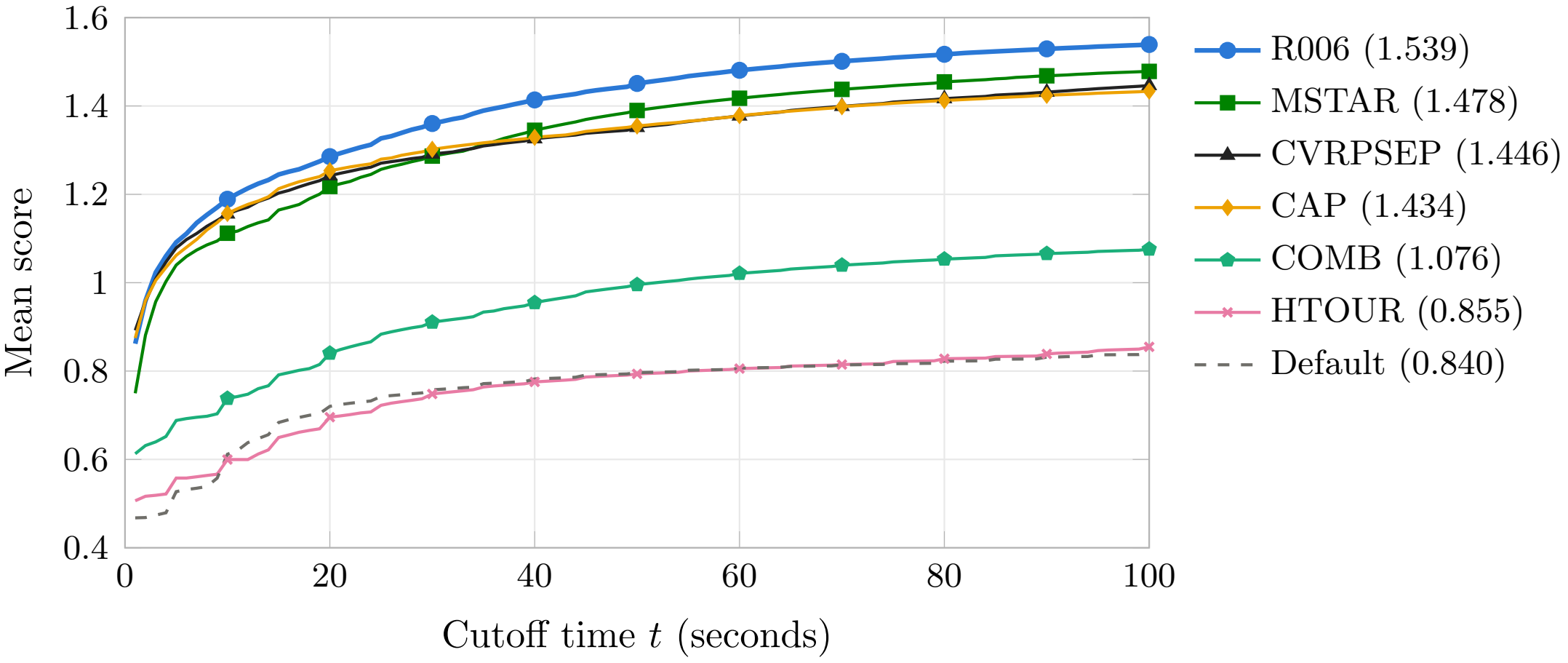

%% file: fig-cvrp-test-paired.tex
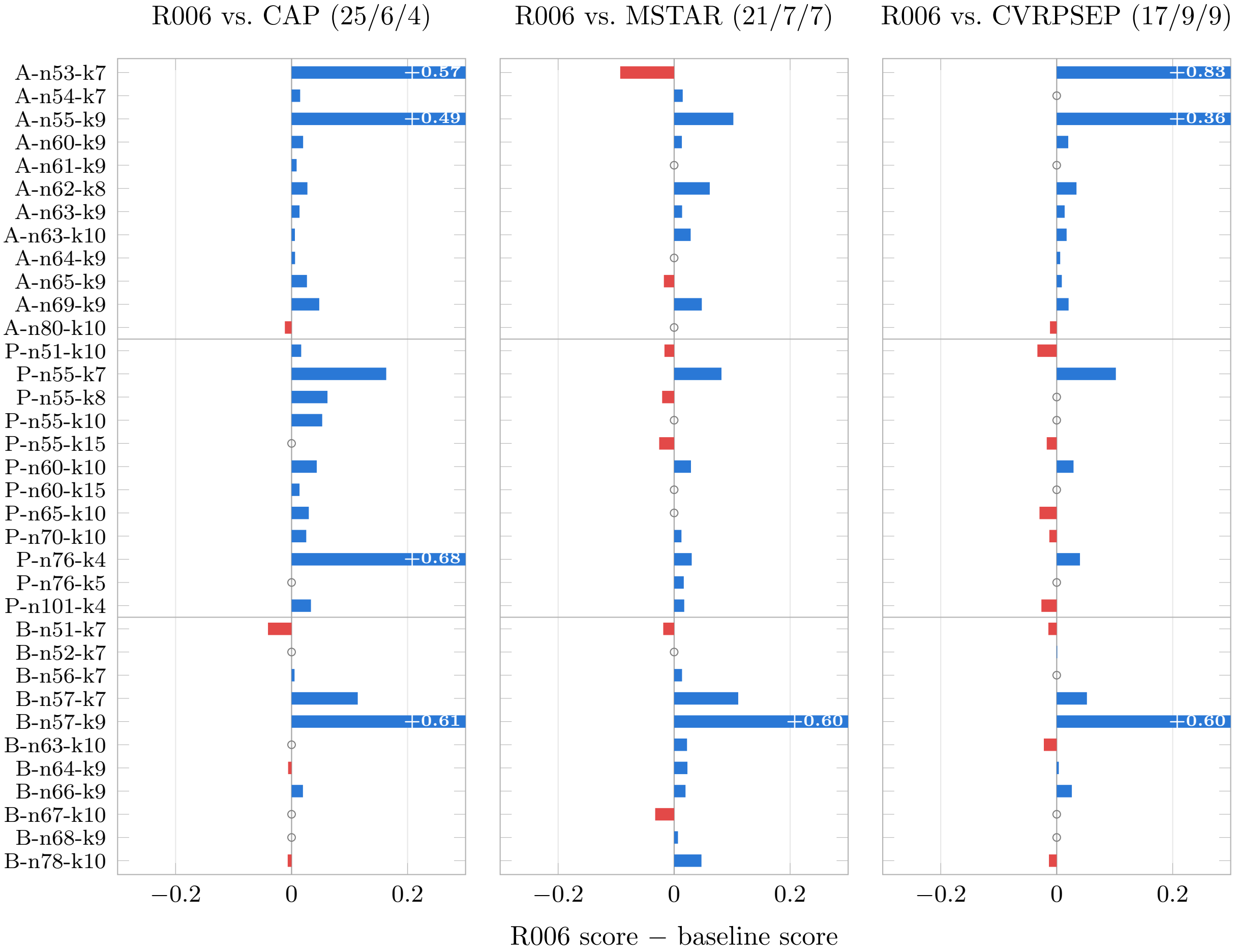
\begin{figure}[tp]
\centering
\definecolor{cBetter}{HTML}{2A78D6}\definecolor{cWorse}{HTML}{E34948}%
\begin{tikzpicture}
\begin{groupplot}[group style={group size=3 by 1, horizontal sep=0.45cm, y descriptions at=edge left},
  width=0.37\linewidth, height=12.2cm, scale only axis=false, xmin=-0.3, xmax=0.3, ymin=0.4, ymax=35.6, y dir=reverse,
  ytick={1,...,35}, yticklabels={{A-n53-k7},{A-n54-k7},{A-n55-k9},{A-n60-k9},{A-n61-k9},{A-n62-k8},{A-n63-k9},{A-n63-k10},{A-n64-k9},{A-n65-k9},{A-n69-k9},{A-n80-k10},{P-n51-k10},{P-n55-k7},{P-n55-k8},{P-n55-k10},{P-n55-k15},{P-n60-k10},{P-n60-k15},{P-n65-k10},{P-n70-k10},{P-n76-k4},{P-n76-k5},{P-n101-k4},{B-n51-k7},{B-n52-k7},{B-n56-k7},{B-n57-k7},{B-n57-k9},{B-n63-k10},{B-n64-k9},{B-n66-k9},{B-n67-k10},{B-n68-k9},{B-n78-k10}}, yticklabel style={font=\scriptsize},
  xtick={-0.2,0,0.2}, xticklabel style={font=\footnotesize, /pgf/number format/fixed}, tick style={gray!60}, axis line style={gray!60},
  xmajorgrids, grid style={gray!18}, title style={font=\small, align=center}, clip=false]
\nextgroupplot[title={R006 vs.\ CAP (25/6/4)}]
\draw[gray!60] (axis cs:-0.3,12.5) -- (axis cs:0.3,12.5);
\draw[gray!60] (axis cs:-0.3,24.5) -- (axis cs:0.3,24.5);
\draw[gray!70] (axis cs:0,0.4) -- (axis cs:0,35.6);
\addplot[xbar, bar shift=0pt, bar width=4.6pt, fill=cBetter, draw=none] coordinates {(0.3000,1) (0.0148,2) (0.3000,3) (0.0199,4) (0.0087,5) (0.0273,6) (0.0137,7) (0.0057,8) (0.0060,9) (0.0265,10) (0.0477,11) (0.0166,13) (0.1632,14) (0.0619,15) (0.0528,16) (0.0434,18) (0.0137,19) (0.0297,20) (0.0253,21) (0.3000,22) (0.0334,24) (0.0051,27) (0.1141,28) (0.3000,29) (0.0196,32)};
\addplot[xbar, bar shift=0pt, bar width=4.6pt, fill=cWorse, draw=none] coordinates {(-0.0116,12) (-0.0407,25) (-0.0060,31) (-0.0067,35)};
\addplot[only marks, mark=o, mark size=1.4pt, color=gray, forget plot] coordinates {(0,17) (0,23) (0,26) (0,30) (0,33) (0,34)};
\node[anchor=east, font=\tiny\bfseries, text=white, inner sep=1.5pt] at (axis cs:0.3,1) {+0.57};
\node[anchor=east, font=\tiny\bfseries, text=white, inner sep=1.5pt] at (axis cs:0.3,3) {+0.49};
\node[anchor=east, font=\tiny\bfseries, text=white, inner sep=1.5pt] at (axis cs:0.3,22) {+0.68};
\node[anchor=east, font=\tiny\bfseries, text=white, inner sep=1.5pt] at (axis cs:0.3,29) {+0.61};
\nextgroupplot[title={R006 vs.\ MSTAR (21/7/7)}, xlabel={R006 score \(-\) baseline score}, xlabel style={font=\small}]
\draw[gray!60] (axis cs:-0.3,12.5) -- (axis cs:0.3,12.5);
\draw[gray!60] (axis cs:-0.3,24.5) -- (axis cs:0.3,24.5);
\draw[gray!70] (axis cs:0,0.4) -- (axis cs:0,35.6);
\addplot[xbar, bar shift=0pt, bar width=4.6pt, fill=cBetter, draw=none] coordinates {(0.0148,2) (0.1021,3) (0.0133,4) (0.0614,6) (0.0137,7) (0.0285,8) (0.0477,11) (0.0816,14) (0.0290,18) (0.0126,21) (0.0303,22) (0.0166,23) (0.0174,24) (0.0136,27) (0.1105,28) (0.3000,29) (0.0222,30) (0.0229,31) (0.0196,32) (0.0066,34) (0.0471,35)};
\addplot[xbar, bar shift=0pt, bar width=4.6pt, fill=cWorse, draw=none] coordinates {(-0.0930,1) (-0.0177,10) (-0.0167,13) (-0.0207,15) (-0.0258,17) (-0.0188,25) (-0.0327,33)};
\addplot[only marks, mark=o, mark size=1.4pt, color=gray, forget plot] coordinates {(0,5) (0,9) (0,12) (0,16) (0,19) (0,20) (0,26)};
\node[anchor=east, font=\tiny\bfseries, text=white, inner sep=1.5pt] at (axis cs:0.3,29) {+0.60};
\nextgroupplot[title={R006 vs.\ CVRPSEP (17/9/9)}]
\draw[gray!60] (axis cs:-0.3,12.5) -- (axis cs:0.3,12.5);
\draw[gray!60] (axis cs:-0.3,24.5) -- (axis cs:0.3,24.5);
\draw[gray!70] (axis cs:0,0.4) -- (axis cs:0,35.6);
\addplot[xbar, bar shift=0pt, bar width=4.6pt, fill=cBetter, draw=none] coordinates {(0.3000,1) (0.3000,3) (0.0199,4) (0.0341,6) (0.0137,7) (0.0171,8) (0.0060,9) (0.0088,10) (0.0205,11) (0.1020,14) (0.0290,18) (0.0401,22) (0.0009,26) (0.0521,28) (0.3000,29) (0.0036,31) (0.0261,32)};
\addplot[xbar, bar shift=0pt, bar width=4.6pt, fill=cWorse, draw=none] coordinates {(-0.0116,12) (-0.0333,13) (-0.0172,17) (-0.0297,20) (-0.0127,21) (-0.0264,24) (-0.0144,25) (-0.0222,30) (-0.0134,35)};
\addplot[only marks, mark=o, mark size=1.4pt, color=gray, forget plot] coordinates {(0,2) (0,5) (0,15) (0,16) (0,19) (0,23) (0,27) (0,33) (0,34)};
\node[anchor=east, font=\tiny\bfseries, text=white, inner sep=1.5pt] at (axis cs:0.3,1) {+0.83};
\node[anchor=east, font=\tiny\bfseries, text=white, inner sep=1.5pt] at (axis cs:0.3,3) {+0.36};
\node[anchor=east, font=\tiny\bfseries, text=white, inner sep=1.5pt] at (axis cs:0.3,29) {+0.60};
\end{groupplot}
\end{tikzpicture}
\caption{R006 score minus the score of CAP, MSTAR, or CVRPSEP on the \(35\) test instances
with a \(1000\)-second cutoff. Blue bars favour R006, red bars favour the
baseline, and circles mark ties. Bars beyond \(\pm0.3\) are truncated and
labelled with their values. Parentheses give R006's wins, ties, and losses.}
\label{fig:cvrp-test-paired}
\end{figure}